\documentclass[11pt,a4paper]{article}

\usepackage[utf8]{inputenc}
\usepackage[T1]{fontenc}
\usepackage{lmodern}
\usepackage[margin=0.92in]{geometry}
\usepackage{amsmath,amssymb,amsthm,mathtools}
\usepackage{graphicx}
\usepackage{booktabs}
\usepackage{array}
\usepackage{xcolor}
\usepackage{enumitem}
\usepackage{microtype}
\usepackage{xspace}
\usepackage{tikz}
\usepackage{pgfplots}
\pgfplotsset{compat=1.18}
\usetikzlibrary{arrows.meta,positioning,shapes.geometric,fit,backgrounds}
\usepackage[colorlinks=true,linkcolor=blue!60!black,citecolor=blue!60!black,urlcolor=blue!60!black]{hyperref}

\theoremstyle{plain}
\newtheorem{theorem}{Theorem}
\newtheorem{corollary}[theorem]{Corollary}
\newtheorem{proposition}[theorem]{Proposition}

\theoremstyle{definition}

\theoremstyle{remark}
\newtheorem{remark}{Remark}

\newcommand{\R}{\mathbb{R}}
\newcommand{\E}{\mathbb{E}}
\newcommand{\Cov}{\mathrm{Cov}}
\newcommand{\SO}{\mathrm{SO}(3)}
\newcommand{\SE}{\mathrm{SE}(3)}
\newcommand{\Otwo}{\mathrm{D}}
\newcommand{\SIGReg}{\textnormal{\textsc{SIGReg}}\xspace}
\newcommand{\VICReg}{\textnormal{\textsc{VICReg}}\xspace}

\hypersetup{pdftitle={From SO(3) to SE(3): Parallax Identifiability in 360-degree JEPA},pdfauthor={Marco Marchesi}}
\title{\textbf{From $\SO$ to $\SE$:\\Parallax Identifiability in $360^\circ$-JEPA}}

\author{
  Marco Marchesi\thanks{Email: \texttt{marco@heynod.si}; ORCID: \href{https://orcid.org/0000-0002-1273-5093}{0000-0002-1273-5093}. Code, datasets, and reproducible benchmarks: \url{https://github.com/marcomarchesi/se3-360jepa}. Interactive project page: \url{https://marcomarchesi.github.io/se3-360jepa/}.}\\
  \textit{Independent Researcher}
}

\date{December 2026}

\begin{document}
\maketitle

\begin{abstract}
Rotating a panoramic camera preserves ray correspondences at every scene depth. This property enables latent prediction in $360^\circ$-JEPA but leaves metric range undetermined by the correspondence alone. We study what camera translation adds to this learning signal. For a single static landmark, we characterize the zero-loss solutions of a rigid-motion consistency objective. They admit a world-frame offset on each connected component. A population mean constraint removes this ambiguity under a shared-offset assumption and centered sampling. For dense prediction, we show that a visible static point with a unique feature match and transverse camera motion has a unique inverse depth given metric poses. We evaluate robust all-pairs consistency and dense latent warping on synthetic panoramas and real Holo360D sequences. On a six-scene subset of Holo360D, latent warping outperformed RGB reprojection. When we retrained both methods without depth-based scene selection and evaluated all 16 test scenes, the ranking reversed. Across three seeds, pooled inverse-depth $R^2$ was $0.548\pm0.035$ for RGB and $0.221\pm0.092$ for latent warping. The geometric signal from translation is available to both methods.
\end{abstract}

\section{Introduction}
\label{sec:intro}

Joint-embedding predictive architectures (JEPAs) learn representations by predicting future or transformed latent embeddings rather than raw pixels~\cite{lecun2022path,bardes2024vjepa}. Recent theoretical analyses have shown that predictability alone is not sufficient for physical state recovery: under multi-timescale dynamics or high-persistence distractors, temporal alignment with whitening or single-time Gaussian regularization (\SIGReg) can discard fast physical state variables in favor of slow nonlinear harmonics or background shortcuts~\cite{klindt2026lejepa,wang2026ap,chen2026impossibility,marchesi2026lejepa}.

A closely related geometric degeneracy arises in spherical ($360^\circ$) vision. Zhang et al.~\cite{zhang2026panojepa} recently introduced $360^\circ$-JEPA, demonstrating that ray-aligned latent prediction under pure 3D camera rotations ($\SO$) efficiently adapts pretrained Vision Transformers to panoramic geometry precisely because pure rotational ray flow is invariant to scene depth and free of parallax occlusion---and explicitly identifying in their discussion the extension to $360^\circ$ video with camera translation, depth-dependent parallax, and dynamic scene motion as a key open direction. Directly addressing that direction, this paper studies the fundamental identifiability question when learning $360^\circ$ world representations under full $\SE$ motion:
\begin{quote}
\emph{Which ambiguities persist under rotational ray alignment, and when does translation supply enough geometric information to recover range?}
\end{quote}

\paragraph{Contributions.}
We construct a depth-independent solution to rotational and forward latent prediction, characterize the remaining ambiguity under translation, and derive conditions for unique per-ray depth. We then evaluate two implementations across seven experiments. The first aggregates estimates of a single static landmark using a robust world-frame loss. The second warps local features using a dense inverse-depth prediction. The experiments examine visibility, motion baselines, odometry errors and transfer across scenes. The theory concerns ideal observations. The experiments test how well these objectives work when those conditions fail.

\section{Related Work}
\label{sec:related}

\paragraph{JEPA Identifiability and Distractor Shortcuts.}
Klindt et al.~\cite{klindt2026lejepa} establish linear identifiability for isotropic Gaussian JEPAs and observe Hermite replacement under anisotropy. Wang and Gao~\cite{wang2026ap} analyze slow-mode shortcuts and propose anisotropic predictors and PairSIGReg, while Chen~\cite{chen2026impossibility} proves an impossibility result for per-view \SIGReg on discrete processes. Marchesi~\cite{marchesi2026lejepa} proves continuous-state total nonlinear collapse under single-time \SIGReg and introduces two-step Chapman--Kolmogorov regularization (CK-\SIGReg) for passive reversible diffusions. In control settings, Li and Song~\cite{li2026cali} and Sun et al.~\cite{sun2026intact} highlight that passive invariance fails under distractors and motivate action-grounding and inverse dynamics. Classical slow-mode methods---SFA~\cite{wiskott2002sfa}, TICA~\cite{molgedey1994tica}, VAMPnets~\cite{mardt2018vampnets}, and Koopman-invariant subspaces~\cite{koopman1931,takeishi2017koopman}---similarly target slow eigenfunctions without distinguishing near-field controllable geometry from distant background rays.

\paragraph{Spherical Vision, Equivariance, and Self-Supervised Depth.}
Zhang et al.~\cite{zhang2026panojepa} introduce $360^\circ$-JEPA using ray-aligned latent prediction under pure $\SO$ camera rotations on pretrained Vision Transformers. Zhou et al.~\cite{zhou2019continuity} study continuous rotation representations on $\SO$, and Cohen et al.~\cite{cohen2018spherical} develop spherical CNNs respecting $S^2$ symmetry. Classical structure-from-motion and self-supervised monocular depth methods~\cite{zhou2017sfmlearner,godard2019monodepth2} rely on dense photometric reprojection (pixel warping loss), which is vulnerable to dynamic foreground objects, illumination changes, and textureless skyboxes. By contrast, our global $\SE$-equivariant parallax triangulation operates purely on 3D latent vectors with zero pixel decoder, zero image warping, and a positive cost for sky-only solutions; our dense per-ray generalization extends $360^\circ$-JEPA's rotational ray alignment to $\SE$ warping of learned pointwise ($1{\times}1$) latent tokens with zero pixel decoder (retaining standard edge-aware disparity smoothness~\cite{godard2019monodepth2}).

\section{Theory: \texorpdfstring{$\SO$}{SO(3)} Depth Blindness vs.\ \texorpdfstring{$\SE$}{SE(3)}-Equivariant Parallax Identifiability}
\label{sec:theory}

\subsection{Spherical scene and camera motion}

Consider a spherical camera moving along discrete trajectories $(R_t, x_t) \in \SO \times \R^3$ ($t = 0, \dots, T{-}1$), where $R_t \in \SO$ is the world-to-camera rotation and $x_t \in \R^3$ is the camera position in world coordinates. Between times $t$ and $t{+}k$, the relative ego-motion in camera frame $t$ is
\begin{equation}
  \Delta R_k := R_{t+k} R_t^\top \in \SO, \qquad
  \Delta t_k := R_t (x_{t+k} - x_t) \in \R^3,
  \label{eq:ego_motion}
\end{equation}
so that consecutive world positions integrate from camera-frame ego-motion alone via $x_0 = 0$ and $x_{t+1} = x_t + R_t^\top \Delta t_1$.

A panoramic observation $I_t$ on $S^2$ renders four physically distinct scene components:
\begin{enumerate}[leftmargin=1.4em,itemsep=1pt]
  \item \textbf{Far-field skybox ($r = \infty$):} celestial unit rays $b_\infty(t) = R_t u_\infty \in S^2$ (for fixed inertial directions $u_\infty \in S^2$), evolving purely by rotation: $b_\infty(t{+}k) = \Delta R_k b_\infty(t)$.
  \item \textbf{Slow non-rigid clouds:} drifting directions $c_j(t) \in S^2$ following an independent high-persistence spherical random walk decoupled from $(\Delta R_k, \Delta t_k)$.
  \item \textbf{Dynamic foreground distractor:} an independently moving 3D object $q_{\mathrm{dyn}}(t) \in \R^3$ that violates rigid-world $\SE$ kinematics and can occlude static geometry via a depth z-buffer.
  \item \textbf{Static near-field landmark:} a rigid 3D landmark at fixed world position $X_{\mathrm{obj}} \in \R^3$ (sampled independently per episode), whose camera-frame 3D position $p_t := R_t(X_{\mathrm{obj}} - x_t)$ and metric depth $r_t := \|p_t\|_2 > 0$ obey the exact affine $\SE$ law
  \begin{equation}
    p_{t+k} = \Delta R_k (p_t - \Delta t_k)
    \iff
    p_t - \Delta R_k^\top p_{t+k} = \Delta t_k
    \iff
    R_{t+k}^\top p_{t+k} + x_{t+k} = R_t^\top p_t + x_t = X_{\mathrm{obj}}.
    \label{eq:se3_law}
  \end{equation}
\end{enumerate}

\subsection{Depth-independent solutions to latent prediction}

\begin{theorem}[$\SO$ Depth Blindness and Far-Field Predictability Shortcuts]
\label{thm:so3_blind}
Suppose orientations are Haar-uniform and independent of landmark and camera positions. Assume a fixed world direction $u_0$ can be read from the sky in each observation as $R_tu_0$. These are sufficient assumptions for the following construction.
\begin{enumerate}[leftmargin=1.4em,itemsep=2pt]
  \item With a fixed camera center, scaling a landmark's initial range while holding its bearing and all other ray observations fixed leaves the entire bearing sequence unchanged. Thus range is geometrically unidentifiable from these rays. If the sampled range is also independent of bearings and nuisance observations, every encoder of those observations has zero mutual information with range. Even when apparent size provides a monocular cue, the encoder $h_{\mathrm{sky}}(I_t)=R_tu_0$ has
  \[
    \E\big\|h_{\mathrm{sky}}(I_t) - \Delta R_k^\top h_{\mathrm{sky}}(I_{t+k})\big\|_2^2 = 0
  \]
  and has isotropic covariance $\Cov(h_{\mathrm{sky}}) = \frac{1}{3} I_3$ (under Haar-uniform $R_t$), while retaining zero mutual information with metric depth: $I(h_{\mathrm{sky}}(I_t); r_t) = 0$.
  \item \textbf{Action-conditioned forward JEPA shortcut under full $\SE$ ($\Delta t_k \neq 0$):} For any learned forward predictor $f_\psi(z, \Delta R_k, \Delta t_k)$ capable of representing the rotation $(z, \Delta R_k, \Delta t_k) \mapsto \Delta R_k z$ (ignoring $\Delta t_k$), choosing that rotation for $f_\psi$, the pair $(h_{\mathrm{sky}}, f_\psi)$ attains \textbf{exact zero forward prediction loss} $\E\|f_\psi(h_{\mathrm{sky}}(I_t), \Delta R_k, \Delta t_k) - h_{\mathrm{sky}}(I_{t+k})\|_2^2 = 0$ and full-rank covariance on $\SE$ trajectories, with $I(h_{\mathrm{sky}}(I_t); r_t) = 0$.
\end{enumerate}
\end{theorem}
\begin{proof}
At fixed center the normalized bearing is $R_t(X_{\mathrm{obj}}-x_t)/\|X_{\mathrm{obj}}-x_t\|$, unchanged by positive radial rescaling. Statistical independence, when assumed, passes to measurable functions. Because $R_t$ is Haar-distributed on $\SO$ independently of $(X_{\mathrm{obj}}, x_t)$, the rotated unit vector $h_{\mathrm{sky}}(I_t) = R_t u_0$ is uniformly distributed on $S^2$, giving $\E[h_{\mathrm{sky}}] = 0$ and $\Cov(h_{\mathrm{sky}}) = \frac{1}{3} I_3$ (hence $\sqrt{3}\,h_{\mathrm{sky}}$ attains zero whitening loss). Since $b_\infty(t{+}k) = \Delta R_k b_\infty(t)$, we have $h_{\mathrm{sky}}(I_t) - \Delta R_k^\top h_{\mathrm{sky}}(I_{t+k}) = R_t u_0 - R_t R_{t+k}^\top R_{t+k} u_0 = 0$ almost surely for every $k$, regardless of $\Delta t_k$. Setting $f_\psi(z, \Delta R_k, \Delta t_k) = \Delta R_k z$ immediately yields zero forward prediction loss under both $\SO$ and $\SE$ while $h_{\mathrm{sky}}(I_t) = R_t u_0$ is statistically independent of $r_t$.
\end{proof}

\subsection{Exact \texorpdfstring{$\SE$}{SE(3)}-Equivariant Parallax Identifiability}

Translation penalizes a purely rotational solution. We distinguish this fact from uniqueness of the recovered landmark.

\begin{theorem}[$\SE$-Equivariant Parallax Identifiability and Unbiased Gauge Fixing]
\label{thm:se3_ident}
Consider the parameter-free $\SE$-equivariant parallax objective
\begin{equation}
  \mathcal{L}_{\SE}(h)
  \;:=\;
  \E\Big[\big\|h(I_t) - \Delta R_k^\top h(I_{t+k}) - \Delta t_k\big\|_2^2\Big].
  \label{eq:se3_loss}
\end{equation}
Assume finite second moments, positive expected squared translation and a static landmark within each episode. For attainability assume $p_t$ is a measurable function of the input, which may fail under occlusion. Form a graph with frames as vertices and compared pairs as edges. For a population formulation, use the invariant components of the pair distribution. Then:
\begin{enumerate}[leftmargin=1.4em,itemsep=2pt]
  \item \textbf{Penalty for a sky-only solution:} Every purely rotational (far-field skybox) encoder $h_{\mathrm{sky}}(I_t) = R_t u$ with $u$ fixed within each episode satisfies $h_{\mathrm{sky}}(I_t) - \Delta R_k^\top h_{\mathrm{sky}}(I_{t+k}) \equiv 0$, and therefore incurs the full irreducible translation penalty $\mathcal{L}_{\SE}(h_{\mathrm{sky}}) = \E[\|\Delta t_k\|_2^2] > 0$.
  \item \textbf{Componentwise ambiguity.} If $\mathcal L_{\SE}(h^*)=0$, define $\delta_t=R_t^\top(h^*(I_t)-p_t)$. On almost every compared pair,~\eqref{eq:se3_law} gives
  \[
    \delta_t - \delta_{t+k} = R_t^\top\big(h^*(I_t) - \Delta R_k^\top h^*(I_{t+k}) - \Delta t_k\big) = 0 \quad \text{a.s.}
  \]
Hence on each connected component $C$ there exists a vector $c_C$ such that
  \begin{equation}
 h^*(I_t)=p_t+R_tc_C,\qquad t\in C.
    \label{eq:gauge_sol}
  \end{equation}
Conversely, every realizable encoder of this form has zero pair loss. If supplied translations are multiplied by $\alpha>0$, replace $p_t$ by $\alpha p_t$ throughout. Range remains ambiguous until the offset is fixed.
  \item \textbf{Population centering.} Assume additionally that every realizable zero-loss residual is shared across components, $c_C=c$ almost surely, and $\E[X_{\mathrm{obj}}-x_t]=0$. Then the objective
  \begin{equation}
    \mathcal{L}_{\SE}^{\mathrm{gauge}}(h)
    \;:=\;
    \mathcal{L}_{\SE}(h) + \lambda\,\big\|\E\big[R_t^\top h(I_t)\big]\big\|_2^2, \qquad \lambda > 0,
    \label{eq:unbiased_gauge}
  \end{equation}
  has the unique zero-loss prediction $h^*(I_t)=p_t$ almost surely for metric translations.
\end{enumerate}
\end{theorem}
\begin{proof}
For Part~1 use $\Delta R_k^\top R_{t+k}=R_t$. For Part~2 the squared residual has expectation zero exactly when it vanishes almost surely. Rotating into the world frame gives
\[
  \big(R_t^\top h^*(I_t) + x_t\big) - \big(R_{t+k}^\top h^*(I_{t+k}) + x_{t+k}\big) = 0 \quad \text{a.s.}
\]
Subtracting the common landmark yields equality of offsets on each edge, hence along every finite path. In the population setting this equality makes the offset invariant under pair transitions. Substitution proves sufficiency and the scaled version. For Part~3 the anchor on a zero-loss solution equals $\lambda\|c\|^2$, and $p_t$ attains zero.
\end{proof}
\begin{remark}[When is the offset shared?]
One sufficient condition is that, within each episode type, the pair process is ergodic on the joint state $(I_t,R_t,p_t)$ and the conditional state laws are mutually absolutely continuous. Invariance makes the residual constant within each type, and equivalence of the laws makes these constants agree. This condition is stronger than continuous motion. For example, if two equally likely episodes have distinguishable backgrounds and observable orientations, an encoder can add opposite offsets $R_tc$ and $-R_tc$. Both pair loss and the centered population anchor vanish despite incorrect range. A squared minibatch mean also includes a sampling variance term.
\end{remark}
\begin{corollary}[Variance in the rotational kernel]
\label{cor:anticollapse}
For $\mathcal D_k(h)=h(I_t)-\Delta R_k^\top h(I_{t+k})$, any observable $s_t=R_tu$ with fixed $u$ satisfies $\mathcal D_k(s)=0$. Thus $h+as$ has the same pair loss as $h$ for every scalar $a$. Under Haar orientations and $u\ne0$, each channel variance grows as $a^2\|u\|^2/3+O(|a|)$ by covariance expansion. A variance floor can therefore be met without improving geometry. This argument concerns the pair loss alone and makes no prediction about optimization dynamics.
\end{corollary}

\subsection{Robust Multi-Horizon World-Frame Triangulation and Equirectangular Symmetry}

While eq.~\eqref{eq:se3_loss} is exact at the population level, raw discrete panoramas with moving distractors and occlusion introduce three practical failure modes that we address cleanly in Proposition~\ref{prop:triang}:
\begin{enumerate}[leftmargin=1.4em,itemsep=1pt]
  \item \textbf{Small displacements.} For unit bearing $d$, the first-order angular displacement after compensating rotation is $\|(I_3-dd^\top)\Delta t_1\|/r_t$ radians. Pixel displacement also depends on latitude and direction. Subpixel motion can still carry information.
  \item \textbf{Occlusion outliers:} Whenever a moving foreground distractor occludes the static landmark at frame $t$, $h(I_t)$ cannot see $p_t$, creating heavy-tailed quadratic outliers in MSE.
  \item \textbf{Sample efficiency across $S^2$:} A $2.6\%$-area landmark appears at arbitrary azimuths and elevations.
\end{enumerate}

\begin{proposition}[All-Pairs World-Frame Cauchy Triangulation with Exact $\Otwo_W \times \mathbb{Z}_2$ Symmetry]
\label{prop:triang}
Define the world-frame triangulated estimate $w_t := R_t^\top h_\theta(I_t) + x_t$.
\begin{enumerate}[leftmargin=1.4em,itemsep=2pt]
  \item \textbf{All-pairs multi-horizon coverage:} Minimizing the pairwise consistency loss over all $\binom{K}{2}$ frame pairs $(s, t)$ sampled within an episode,
  \begin{equation}
    \mathcal{L}_{\mathrm{triang}}(\theta)
    \;=\;
    \frac{1}{K^2}\sum_{s,t=1}^{K}
    \frac{\sigma^2}{2}\log\!\left(1 + \frac{\|w_s - w_t\|_2^2}{\sigma^2}\right)
    \;+\;
    \lambda_c \big\|\E[R_t^\top h_\theta(I_t)]\big\|_2^2,
    \label{eq:cauchy_triang}
  \end{equation}
  aggregates all sampled time differences. This does not guarantee a transverse baseline. For a pair residual $v=w_s-w_t$, the Cauchy gradient $v/(1+\|v\|^2/\sigma^2)$ has norm at most $\sigma/2$ and tends to zero as $\|v\|\to\infty$.
  \item \textbf{Zero-blur $4W$-fold discrete spherical symmetry:} For any azimuthal pixel roll by $m \in \{0,\dots,W{-}1\}$ columns (exact rotation $R_z(2\pi m / W)$), horizontal flip ($y \mapsto -y$), and vertical flip ($z \mapsto -z$), the pixel permutation $g \in \Otwo_W \times \mathbb{Z}_2$ ($|\Otwo_{48} \times \mathbb{Z}_2| = 192$) acts without interpolation blur on the equirectangular grid with exact orthogonal action $M_g \in \mathrm{O}(3)$ on camera rays. Indeed, rolls add a longitude increment and reflections reverse longitude or latitude. The inverse action $M_g^\top$ maps predictions back to the original frame for training. The augmentation does not guarantee an equivariant network.
\end{enumerate}
\end{proposition}

\subsection{Dense Multi-Object \texorpdfstring{$\SE$}{SE(3)} Parallax Warping and Local Tokenization}
\label{sec:dense_theory}

We next consider a separate inverse-depth prediction for each ray.

\begin{proposition}[Dense Per-Ray $\SE$ Parallax Identifiability and Commuting Local Tokenization]
\label{prop:dense_se3}
For each spherical pixel ray $d_{ij} \in S^2$ with predicted inverse depth $\hat{\kappa}_{ij} \ge 0$, wherever $d_{ij}-\hat\kappa_{ij}\Delta t_k\ne0$, define the $\SE$ spherical ray warp $\Phi_{\Delta R_k, \Delta t_k, \hat{\kappa}}$ by
\begin{equation}
  u_{ij}(\hat{\kappa})
  \;:=\;
  \frac{\Delta R_k\big(d_{ij} - \hat{\kappa}_{ij}\,\Delta t_k\big)}{\big\|\Delta R_k\big(d_{ij} - \hat{\kappa}_{ij}\,\Delta t_k\big)\big\|_2},
  \qquad
  \hat{\kappa}_{ij}' \;=\; \frac{\hat{\kappa}_{ij}}{\|d_{ij} - \hat{\kappa}_{ij}\,\Delta t_k\|_2}.
  \label{eq:dense_se3_warp}
\end{equation}
Then:
\begin{enumerate}[leftmargin=1.4em,itemsep=2pt]
  \item \textbf{Sensitivity.} Write $d=d_{ij}$, $b=\Delta t_k$, $Q=\Delta R_k$, $s=\|d-\kappa b\|$ and $v=(d-\kappa b)/s$. Then
  \[
  u'(\kappa)=-Q(I_3-vv^\top)b/s,\qquad
  u'(0)=-Q(I_3-dd^\top)b.
  \]
  For $b=0$ the warp is constant in inverse depth. At $\kappa=0$ its value is also $Qd$, but its right derivative is nonzero for transverse motion. Fixing $\kappa$ to zero removes the trainable variable.
  \item \textbf{Identification from a match.} Suppose $b$ is known in metric units and is not parallel to $d$. A static point visible in both frames with a unique exact feature match along the candidate locus has a unique zero-residual inverse depth. This includes a fixed direction at infinity if the same match condition holds.
  \item \textbf{Continuous pointwise maps.} For a fixed pointwise map $E$, $(E\circ I)\circ\Phi=E\circ(I\circ\Phi)$. This statement alone does not imply unique matches.

\end{enumerate}
\end{proposition}
\begin{proof}
Differentiating $s$ gives $s'=-v^\top b$, yielding Part~1 by the quotient rule. A point at $d/\kappa$ transforms to $Q(d-\kappa b)/\kappa$ for $\kappa>0$, with the limiting bearing $Qd$ at infinity. If two candidate bearings coincide, $d-\kappa_1 b=\eta(d-\kappa_2 b)$ for some $\eta>0$. Linear independence gives $\eta=1$ and $\kappa_1=\kappa_2$. The match assumption then gives Part~2. Part~3 follows by associativity of composition.
\end{proof}

\begin{remark}[Pointwise Commutation vs.\ Stop-Gradient Local Tokenizers]
A pointwise tokenizer cannot access neighboring pixels. Nonlinear encoders generally do not commute with bilinear resampling, and per-frame standardization depends on the visible region. Variance regularization~\cite{bardes2022vicreg} does not ensure injectivity. Repeated textures, occlusion, motion and illumination changes can all invalidate the match hypothesis. Detaching a $3\times3$ tokenizer blocks direct warp gradients into its parameters but leaves spatial mixing possible. We evaluate both choices empirically.
\end{remark}

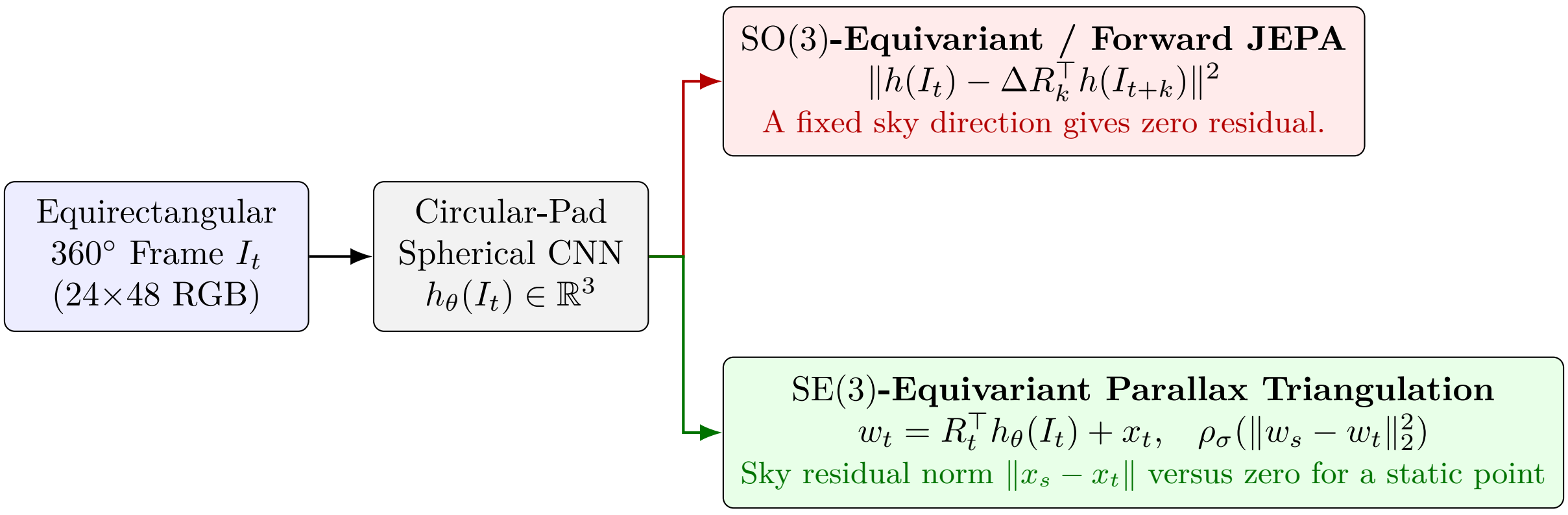
\begin{figure}[t]
\centering
\begin{tikzpicture}[
  box/.style={draw, rounded corners=3pt, align=center, font=\small, inner sep=5pt, minimum height=1.15cm},
  arr/.style={-{Latex[length=2.3mm]}, thick}
]
  \node[box, fill=blue!7, minimum width=3.1cm] (img) {Equirectangular\\$360^\circ$ Frame $I_t$\\($24{\times}48$ RGB)};
  \node[box, fill=gray!10, right=0.65cm of img, minimum width=2.8cm] (enc) {Circular-Pad\\Spherical CNN\\$h_\theta(I_t) \in \R^3$};

  \node[box, fill=red!8, above right=0.25cm and 0.75cm of enc, minimum width=5.6cm] (so3) {
    \textbf{$\SO$-Equivariant / Forward JEPA}\\
    $\|h(I_t)-\Delta R_k^\top h(I_{t+k})\|^2$\\
    \footnotesize\textcolor{red!70!black}{A fixed sky direction gives zero residual.}
  };

  \node[box, fill=green!9, below right=0.25cm and 0.75cm of enc, minimum width=5.6cm] (se3) {
    \textbf{$\SE$-Equivariant Parallax Triangulation}\\
    $w_t = R_t^\top h_\theta(I_t) + x_t$,\quad $\rho_\sigma(\|w_s - w_t\|_2^2)$\\
    \footnotesize\textcolor{green!45!black}{Sky residual norm $\|x_s-x_t\|$ versus zero for a static point}
  };

  \draw[arr] (img) -- (enc);
  \draw[arr, red!70!black] (enc.east) -- ++(0.35,0) |- (so3.west);
  \draw[arr, green!45!black] (enc.east) -- ++(0.35,0) |- (se3.west);
\end{tikzpicture}
\caption{For a fixed sky direction, rotation prediction is exact. The same prediction incurs the squared displacement of the camera under the affine pair objective. A static landmark instead has constant estimated world position at the true solution.}
\label{fig:mechanism}
\end{figure}

\section{Experiments}
\label{sec:experiments}

We evaluate geometric predictions and frozen-feature probes separately. Supervised baselines and probes use labels. The self-supervised objectives use no depth targets. Our rotation-only controls implement the ray geometry of Zhang et al.~\cite{zhang2026panojepa} within our own architectures and losses. They do not reproduce the original masked predictor, momentum teacher or pretrained checkpoints. In particular, a weak probe result in our controls does not bound the performance of their model.

\begin{figure}[t]
\centering
\includegraphics[width=\textwidth]{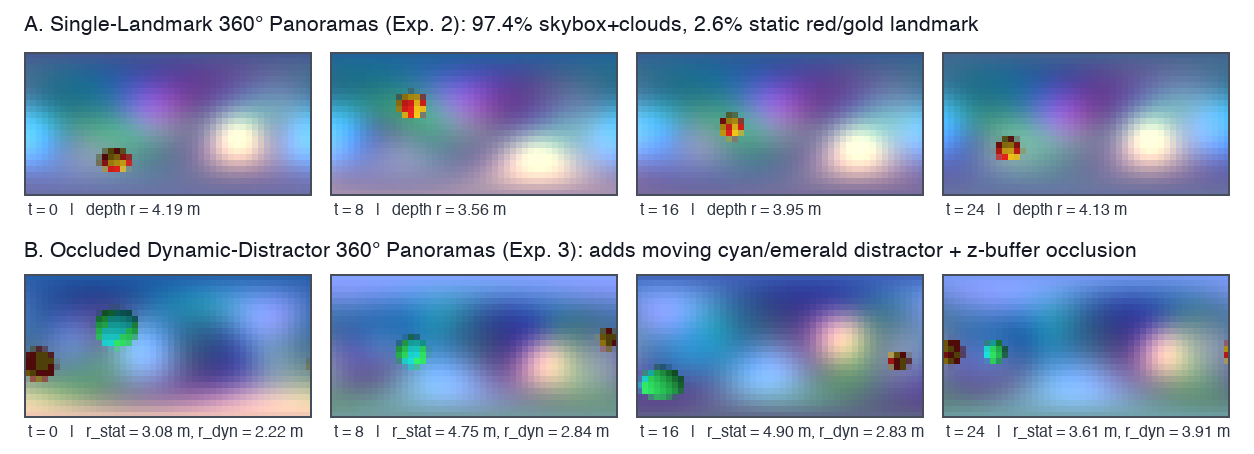}
\caption{\textbf{Procedural $24{\times}48$ $360^\circ$ equirectangular RGB benchmarks.} \textbf{A (Experiment~2):} Single textured static landmark ($R_{\mathrm{obj}}{=}1.05$\,m, $2.6\%$ of pixels) against a rich multi-frequency far-field skybox and drifting clouds ($97.4\%$ of pixels). \textbf{B (Experiment~3):} Adds an independently moving cyan/emerald foreground distractor sphere ($R_{\mathrm{dyn}}{=}0.95$\,m) with true z-buffer mutual occlusion (notice exact $360^\circ$ azimuthal seam wraparound at $t{=}0, 24$).}
\label{fig:panoramas}
\end{figure}

\subsection{Experiment 1: 12D Spherical Ray Vectors (Clean Geometric Proof-of-Concept)}
\label{sec:exp1}

We first isolate the pure spherical geometry on 12D ray-vector observations $x_t = (\hat{p}_t, b_1(t), b_2(t), c_t) \in \R^{12}$ combining one near-field bearing $\hat{p}_t = p_t / r_t$, two far-field celestial rays $b_1, b_2$ ($r = \infty$), and one slow drifting cloud ray $c_t$ ($\rho = 0.96$), evaluated on both $\SE$ \texttt{translation\_parallax} and $\SO$ \texttt{pure\_rotation} ($\Delta t = 0$) across 5 seeds with an identical 3,123-parameter MLP encoder ($d = 3$).

\begin{table}[t]
\centering
\caption{Experiment~1. Ray-vector results from the archived plain-notes configuration, with five seeds per learned method. We report means and the minimum range $R^2$ in parentheses. Both translation inverse-dynamics variants recover range on moving-camera sequences.}
\label{tab:exp1_rays}
\footnotesize
\setlength{\tabcolsep}{4.5pt}
\resizebox{\textwidth}{!}{%
\begin{tabular}{@{}lcccccc@{}}
\toprule
Method (5 seeds, 3,123 params) & $R^2(p_t)$ lin & $R^2(r_t)$ MLP (min) & Depth RMSE & 5-step $R^2(r_{t+5})$ & Far-bg $R^2$ & Cloud $R^2$ \\
\midrule
\multicolumn{7}{l}{\textit{Condition 1: $\SE$ \texttt{translation\_parallax} ($\Delta t \neq 0$)}} \\
Raw 12D Observation Reference & $0.944$ & $0.983$ & $0.095$ & $0.202$ & $1.000$ & $1.000$ \\
\texttt{passive\_ray\_jepa} & $0.082$ & $-0.078$ ($-0.153$) & $0.748$ & $-0.072$ & $0.258$ & $0.416$ \\
\texttt{passive\_sigreg} & $0.094$ & $-0.074$ ($-0.104$) & $0.746$ & $-0.070$ & $0.242$ & $0.460$ \\
\texttt{ego\_fwd\_jepa} & $0.141$ & $-0.065$ ($-0.126$) & $0.743$ & $-0.075$ & $0.291$ & $0.237$ \\
\texttt{ego\_pred\_ae} & $0.057$ & $-0.062$ ($-0.073$) & $0.743$ & $-0.054$ & $0.059$ & $0.689$ \\
\texttt{ego\_idm} & $0.984$ & $0.911$ ($0.889$) & $0.215$ & $0.886$ & $-0.036$ & $-0.063$ \\
\textbf{\texttt{ego\_idm\_fwd}} & $0.984$ & $0.913$ ($0.898$) & $0.213$ & $0.896$ & $-0.035$ & $-0.063$ \\
\midrule
\multicolumn{7}{l}{\textit{Condition 2: $\SO$ \texttt{pure\_rotation} ($\Delta t = 0$)}} \\
\texttt{passive\_ray\_jepa} & $0.227$ & $-0.330$ ($-0.409$) & $0.770$ & --- & $0.270$ & $0.046$ \\
\texttt{ego\_fwd\_jepa} & $0.237$ & $-0.324$ ($-0.436$) & $0.769$ & --- & $0.267$ & $-0.020$ \\
\texttt{ego\_idm\_fwd} (rot.\ IDM) & $0.337$ & $-0.224$ ($-0.272$) & $0.739$ & --- & $0.260$ & $-0.052$ \\
\bottomrule
\end{tabular}}
\end{table}

Table~\ref{tab:exp1_rays} illustrates the shortcut in Theorem~\ref{thm:so3_blind}: \texttt{ego\_fwd\_jepa} collapses onto far-field rays ($R^2(r_t) = -0.065$, far-background $+0.291$), while \texttt{ego\_idm\_fwd} recovers metric depth ($R^2 = 0.913$, min $0.898$) and 5-step depth rollout ($0.896$ vs.\ raw 12D $0.202$) with low distractor probe scores. Under $\SO$ \texttt{pure\_rotation}, even \texttt{ego\_idm\_fwd} fails depth completely ($-0.224$). The raw bearing vector itself predicts range well in the translation split. This is consistent with statistical dependencies in the data and illustrates why geometric ambiguity does not imply statistical independence.

\subsection{Experiment 2: Raw \texorpdfstring{$24{\times}48$}{24x48} Equirectangular Pixels, Unstructured IDM Failure, and Horizon Sensitivity}
\label{sec:exp2}

We next jump from 12D ray vectors to physically exact ray-traced $24{\times}48$ RGB equirectangular panoramas (180 train / 45 val / 55 untouched test episodes $\times$ 40 steps; Figure~\ref{fig:panoramas}A). The anti-aliased textured static sphere occupies only $2.58\%$ of pixels ($97.42\%$ far-field skybox + clouds). All 7 self-supervised methods share an identical 58,299-parameter circular-padding spherical ConvNet encoder (\texttt{Pixel360Encoder}, $d=3$) with fixed camera-ray positional encoding, identical $k=4$ horizon pairs ($2.28$\,px mean parallax), and identical 700-step budget. A supervised pixel CNN oracle trained with ground-truth $(p_t, r_t)$ labels achieves $R^2(p_t) = 0.984$, $R^2(r_t) = 0.867$ on \texttt{translation\_parallax} (and $0.940$ on \texttt{pure\_rotation}), confirming monocular depth is cleanly encoded in the raw pixels.

\begin{table}[t]
\centering
\caption{Experiment~2. Results on $24\times48$ RGB test panoramas with a 58,299-parameter CNN and horizon $k=4$. The parallax model has wide variation across three training seeds. Its mean includes the low-scoring run.}
\label{tab:exp2_pixels}
\footnotesize
\setlength{\tabcolsep}{4.5pt}
\resizebox{\textwidth}{!}{%
\begin{tabular}{@{}lcccccc@{}}
\toprule
Method ($k=4$, 58,299 params) & $R^2(p_t)$ lin & $R^2(r_t)$ MLP & Depth RMSE & Norm $\alpha\|z\|$ & 5-step $\SE$ $r_{t+5}$ & Skybox $R^2$ \\
\midrule
\textit{Supervised Pixel CNN Oracle (labels)} & $0.984$ & $0.867$ & $0.270$ & --- & --- & --- \\
\texttt{passive\_ray\_jepa} (3 seeds) & $-0.027$ & $-0.047$ & $0.759$ & $-0.166$ & $-4.388$ & $+0.303$ \\
\texttt{passive\_sigreg} (3 seeds) & $-0.036$ & $-0.051$ & $0.760$ & $-1.996$ & $-6.088$ & $+0.220$ \\
\texttt{ego\_fwd\_jepa} (3 seeds) & $-0.026$ & $-0.021$ & $0.749$ & $-0.029$ & $-4.152$ & $+0.315$ \\
\texttt{so3\_equiv\_jepa} (3 seeds) & $-0.025$ & $-0.001$ & $0.742$ & $+0.033$ & $-3.899$ & $+0.314$ \\
\texttt{ego\_idm\_mlp} (MLP + known $\Delta R_4$) & $-0.025$ & $-0.058$ & $0.762$ & $-1.666$ & $-4.299$ & $+0.220$ \\
\texttt{ego\_pred\_ae} (pixel next-frame AE) & $-0.018$ & $-0.026$ & $0.751$ & $-0.341$ & $-3.993$ & $+0.302$ \\
\midrule
\textbf{\texttt{se3\_parallax\_jepa} (mean, 3 seeds)} & \textbf{+0.748} & \textbf{+0.615} & \textbf{0.409} & $-0.722$ & $-12.05$ & \textbf{+0.001} \\
\quad $\hookrightarrow$ seed 0 (unsup.\ loss $0.029$) & \textbf{+0.991} & \textbf{+0.899} & \textbf{0.235} & \textbf{+0.895} & \textbf{+0.889} & $-0.007$ \\
\quad $\hookrightarrow$ seed 2 (unsup.\ loss $0.073$) & \textbf{+0.980} & \textbf{+0.849} & \textbf{0.288} & \textbf{+0.819} & \textbf{+0.758} & $-0.009$ \\
\quad $\hookrightarrow$ seed 1 (unsup.\ loss $0.349$, mid-escape) & $+0.273$ & $+0.096$ & $0.705$ & $-3.879$ & $-37.80$ & $+0.018$ \\
\midrule
\texttt{pure\_rotation / so3\_equiv\_jepa} (3 seeds) & $-0.028$ & $-0.065$ & $0.781$ & --- & --- & $+0.301$ \\
\bottomrule
\end{tabular}}
\end{table}

\begin{figure}[t]
\centering
\begin{tikzpicture}
\begin{axis}[
  width=0.86\textwidth,
  height=5.2cm,
  xlabel={Mean angular parallax $\bar{\delta}_{\mathrm{px}}(k)$ (pixels on $24{\times}48$ grid)},
  ylabel={Held-out Test $R^2$},
  xmin=0.5, xmax=3.2,
  ymin=-0.12, ymax=1.18,
  grid=both,
  grid style={gray!20},
  legend pos=south east,
  legend style={font=\small, fill=white, fill opacity=0.9},
  tick label style={font=\small},
  label style={font=\small},
  every axis plot/.append style={line width=1.4pt, mark size=2.6pt}
]
  \draw[dashed, thick, red!70!black] (axis cs:1.0, -0.12) -- (axis cs:1.0, 1.18)
    node[pos=0.35, right, font=\footnotesize, text=red!70!black] {1.0\,px reference};
  \addplot[color=blue!75!black, mark=*] coordinates {
    (0.79, 0.0029)
    (1.37, 0.9279)
    (1.85, 0.9861)
    (2.28, 0.9897)
    (2.97, 0.9873)
  };
  \addlegendentry{3D Position $R^2(p_t)$ (linear)}

  \addplot[color=teal!80!black, mark=square*] coordinates {
    (0.79, 0.0205)
    (1.37, 0.6968)
    (1.85, 0.8694)
    (2.28, 0.8760)
    (2.97, 0.8425)
  };
  \addlegendentry{Metric Depth $R^2(r_t)$ (MLP)}

  \addplot[color=orange!85!black, mark=triangle*, dashed] coordinates {
    (0.79, 0.053)
    (1.37, -0.009)
    (1.85, -0.008)
    (2.28, -0.007)
    (2.97, -0.008)
  };
  \addlegendentry{Far-Field Skybox Leakage $R^2(R_t)$}

  \node[font=\scriptsize, above] at (axis cs:0.79, 0.06) {$k{=}1$};
  \node[font=\scriptsize, above left] at (axis cs:1.37, 0.93) {$k{=}2$};
  \node[font=\scriptsize, above] at (axis cs:1.85, 0.99) {$k{=}3$};
  \node[font=\scriptsize, above] at (axis cs:2.28, 0.99) {$k{=}4$};
  \node[font=\scriptsize, above] at (axis cs:2.97, 0.99) {$k{=}6$};
\end{axis}
\end{tikzpicture}
\caption{Horizon sweep in Experiment~2 (separate runs with seed 2). The largest improvement occurs between $k=1$ and $k=2$. The one-pixel line is a visual reference. The sweep does not isolate a universal threshold because changing the horizon also changes the distribution of motion.}
\label{fig:cliff}
\end{figure}
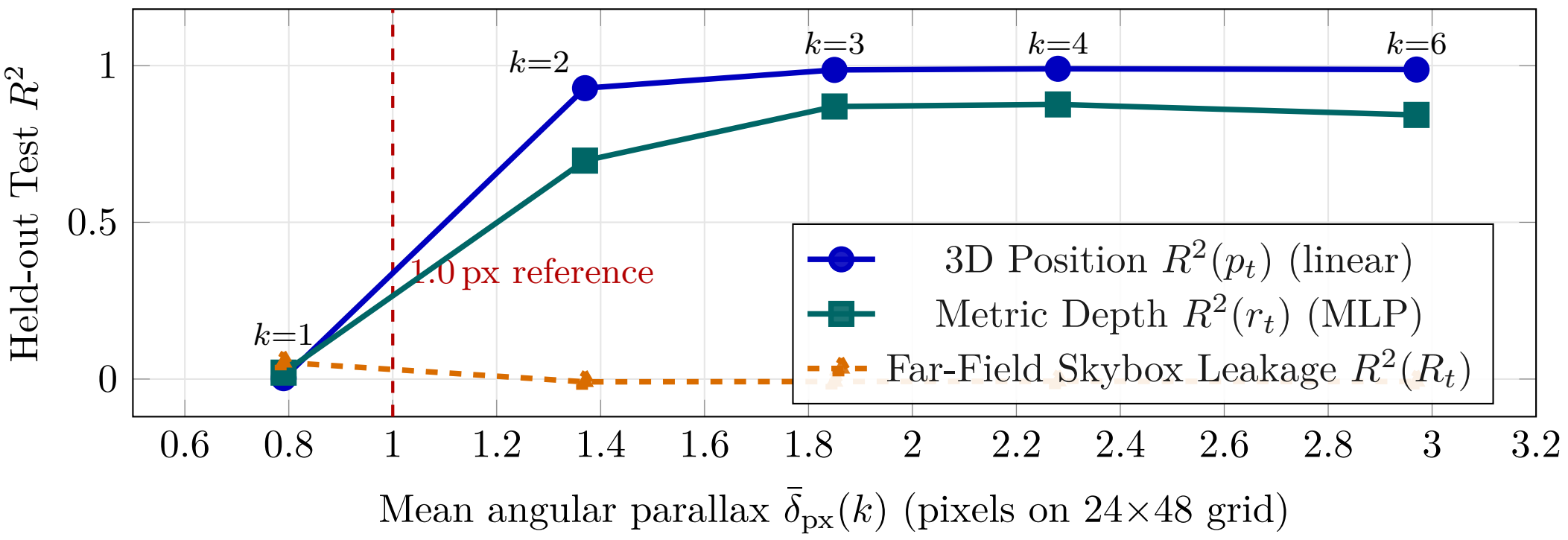

\paragraph{Three sharp empirical boundaries on raw pixels.}
\begin{enumerate}[leftmargin=1.4em,itemsep=2pt]
  \item \textbf{Inverse dynamics and parallax.} The MLP inverse-dynamics baseline has mean range $R^2=-0.058$. The parallax model reaches $0.615$ on average, below the supervised reference ($0.867$). The best seed reaches $0.899$, but the worst scores $0.096$ and has five-step range $R^2=-37.80$.
  \item \textbf{Anti-collapse regularizers backfire (Corollary~\ref{cor:anticollapse}):} Adding a VICReg-style variance floor ($0.1 \sum_j \max(0, 1{-}\mathrm{std}(z_j))^2$) to \texttt{se3\_parallax\_jepa} across 3 seeds collapses validation depth from $+0.87$ to $-0.032$ ($[-0.058, -0.010]$) while inflating skybox encoding from $-0.018$ to $+0.298$.
  \item \textbf{Horizon sensitivity (Figure~\ref{fig:cliff}):} Sweeping horizon $k \in \{1, 2, 3, 4, 6\}$ on the untouched test split shows a large gain between $0.79$ and $1.37$ pixels of mean angular parallax: $k{=}1$ ($0.79$\,px) fails completely ($R^2(p_t){=}+0.003$, $R^2(r_t){=}+0.021$), while $k{=}2$ ($1.37$\,px) jumps immediately to $R^2(p_t){=}+0.928$, $R^2(r_t){=}+0.697$, peaking at $k{=}4$ ($2.28$\,px, $R^2(p_t){=}+0.990$, $R^2(r_t){=}+0.876$).
\end{enumerate}

\subsection{Experiment 3: Occluded \texorpdfstring{$360^\circ$}{360-deg} Panoramas with Moving Foreground Distractor (Unified 5-Seed Equal-Budget Benchmark)}
\label{sec:exp3}

Experiment~2 still had two limitations: pairwise $k{=}4$ MSE suffered a delayed saddle-escape tail on 1/3 seeds, and the scene had no moving foreground distractors or occlusion. Experiment~3 introduces an independently moving cyan/emerald foreground sphere $q_{\mathrm{dyn}}(t)$ ($R_{\mathrm{dyn}}{=}0.95$\,m) that violates rigid-world $\SE$ kinematics and occludes the static landmark via a depth z-buffer (120 train / 35 val / 45 untouched private test episodes $\times$ 32 steps; Figure~\ref{fig:panoramas}B).

We evaluate \textbf{all 5 methods across 5 seeds ($0\text{--}4$) under a matched 160-epoch single-pass budget} (zero restarts, exact 58,299-param \texttt{Pixel360Encoder}) using Proposition~\ref{prop:triang}'s all-pairs world-frame Cauchy triangulation with exact $192$-fold $\Otwo_{48} \times \mathbb{Z}_2$ symmetry and centering penalty $\lambda_c \|\E[R_t^\top h]\|_2^2$ (\texttt{se3\_cauchy\_world\_sym}), alongside an ablation removing Cauchy loss and dihedral symmetry (\texttt{se3\_mse\_world\_nosym}), matched \texttt{so3\_equiv\_jepa}, matched \texttt{ego\_fwd\_jepa}, and a \texttt{pure\_rotation} ($\Delta t = 0$) control.

\begin{table}[t]
\centering
\caption{\textbf{Experiment~3 (Occluded $360^\circ$ RGB Panoramas + Moving Foreground Distractor, untouched private test, 5 seeds, strictly equal 160-epoch single-pass budget, zero restarts).} Auto-generated directly from \texttt{taskC\_5seed\_paper\_test.json} (zero transcription drift). Mean (worst-seed min) across all 5 seeds ($0\text{--}4$).}
\label{tab:exp3_occluded}
\footnotesize
\setlength{\tabcolsep}{4.5pt}
\resizebox{\textwidth}{!}{%
\begin{tabular}{@{}lcccccc@{}}
\toprule
Method (5 seeds, 160 ep, 58,299 params) & $R^2(p_t)$ lin (min) & $R^2(r_t)$ MLP (min) & 5-step $r_{t+5}$ & Zero-shot $\SE$ $r_{t+5}$ & $q_{\mathrm{dyn}}$ $R^2$ & Skybox $R^2$ \\
\midrule
\multicolumn{7}{l}{\textit{Condition 1: $\SE$ \texttt{translation\_parallax} ($\Delta t \neq 0$, occluded + moving distractor)}} \\
\texttt{ego\_fwd\_jepa} (matched 160 ep) & $-0.053$ ($-0.072$) & $-0.183$ ($-0.240$) & $-0.252$ & $-0.218$ & $-0.055$ & $+0.257$ \\
\texttt{so3\_equiv\_jepa} (160 ep) & $-0.055$ ($-0.059$) & $-0.007$ ($-0.033$) & $-0.102$ & $-2.481$ & $-0.042$ & $+0.318$ \\
\texttt{se3\_mse\_world\_nosym} (ablation) & $+0.563$ ($+0.200$) & $+0.179$ ($-0.310$) & $+0.211$ & $-1.277$ & $-0.028$ & $-0.016$ \\
\textbf{\texttt{se3\_cauchy\_world\_sym} (ours)} & \textbf{$+0.992$ ($+0.982$)} & \textbf{$+0.886$ ($+0.777$)} & \textbf{$+0.784$} & \textbf{$+0.877$} & $-0.037$ & $-0.033$ \\
\midrule
\multicolumn{7}{l}{\textit{Condition 2: $\SO$ \texttt{pure\_rotation} ($\Delta t = 0$, identical architecture \& symmetry)}} \\
\texttt{se3\_cauchy\_world\_sym} ($\Delta t=0$) & $-0.007$ ($-0.011$) & $+0.140$ ($+0.026$) & --- & --- & $-0.009$ & $-0.024$ \\
\bottomrule
\end{tabular}}
\end{table}

\begin{figure}[t]
\centering
\begin{tikzpicture}
\begin{axis}[
  ybar,
  width=0.90\textwidth,
  height=5.0cm,
  bar width=11pt,
  ylabel={Untouched Private Test $R^2$ (5-seed mean)},
  symbolic x coords={ego\_fwd, so3\_equiv, se3\_mse\_nosym, se3\_cauchy\_sym, pure\_rot\_dt0},
  xtick=data,
  xticklabels={\texttt{ego\_fwd\_jepa}, \texttt{so3\_equiv\_jepa}, \texttt{se3\_mse\_nosym}, \textbf{\texttt{se3\_cauchy\_sym}}, \texttt{pure\_rot} ($\Delta t{=}0$)},
  xticklabel style={font=\footnotesize},
  ymin=-0.28, ymax=1.24,
  grid=major,
  grid style={gray!20},
  legend pos=north west,
  legend style={font=\footnotesize, fill=white, fill opacity=0.9},
  nodes near coords,
  nodes near coords style={font=\tiny, rotate=90, anchor=west},
  every node near coord/.append style={/pgf/number format/fixed, /pgf/number format/precision=2}
]
  \addplot[fill=blue!65!black] coordinates {(ego\_fwd,-0.053) (so3\_equiv,-0.055) (se3\_mse\_nosym,0.563) (se3\_cauchy\_sym,0.992) (pure\_rot\_dt0,-0.007)};
  \addlegendentry{3D Position $R^2(p_t)$ (lin)}
  \addplot[fill=teal!75!black] coordinates {(ego\_fwd,-0.183) (so3\_equiv,-0.007) (se3\_mse\_nosym,0.179) (se3\_cauchy\_sym,0.886) (pure\_rot\_dt0,0.140)};
  \addlegendentry{Metric Depth $R^2(r_t)$ (MLP)}
\end{axis}
\end{tikzpicture}
\caption{\textbf{Experiment~3 (5-seed equal-budget occluded benchmark on untouched private test).} All-pairs world-frame Cauchy triangulation with exact $192$-fold $\Otwo_{48} \times \mathbb{Z}_2$ symmetry (\texttt{se3\_cauchy\_world\_sym}) achieves 5/5 clean single-pass convergence (worst-seed depth $R^2 = +0.777$) while \texttt{ego\_fwd\_jepa}, \texttt{so3\_equiv\_jepa}, and the $\Delta t = 0$ control fail metric depth.}
\label{fig:exp3_bars}
\end{figure}
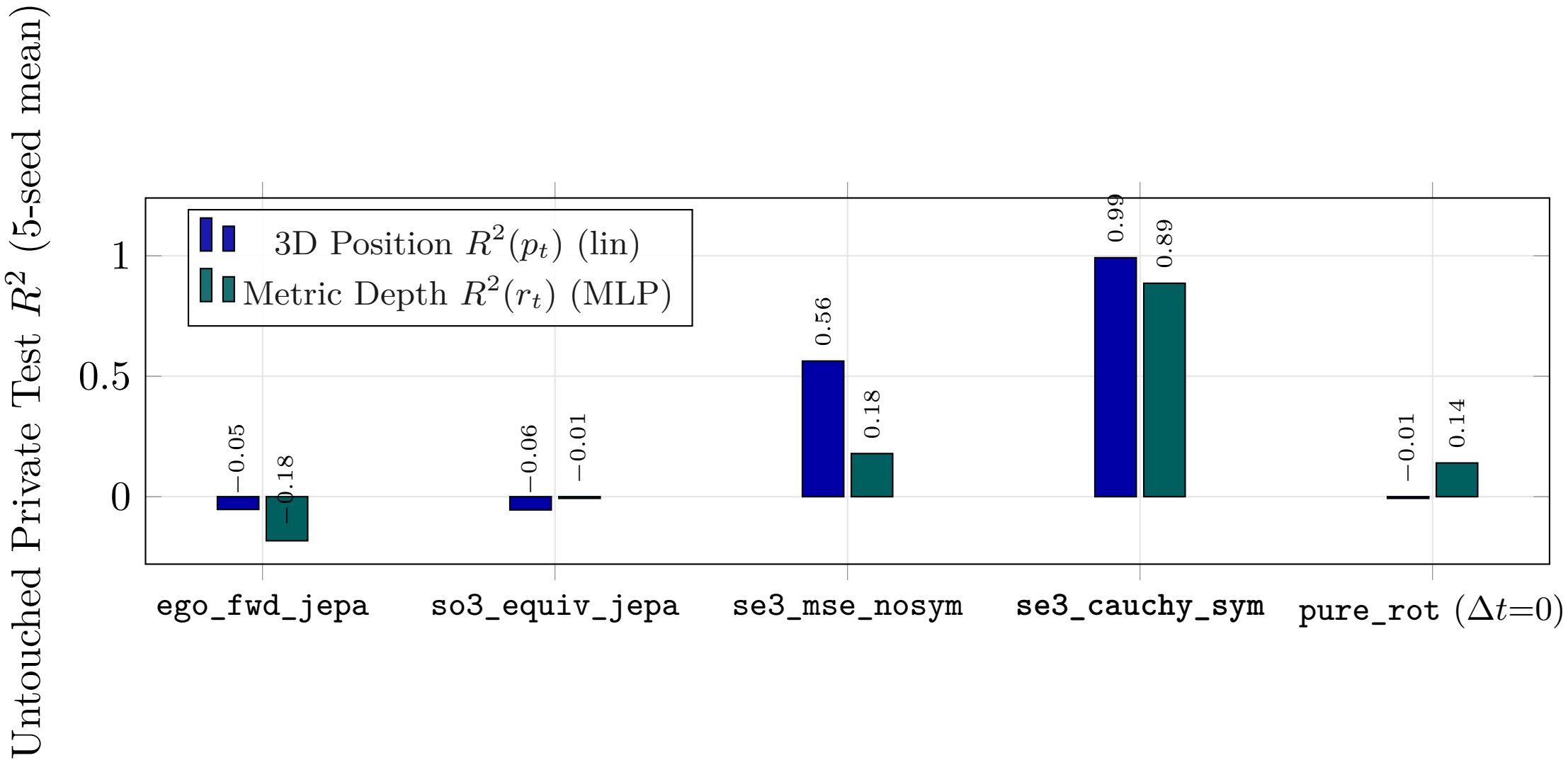

Table~\ref{tab:exp3_occluded} and Figure~\ref{fig:exp3_bars} report mean position and range $R^2$ of $0.992$ and $0.886$ for the robust estimator. The minimum range score was $0.777$ over five seeds. The corresponding mean for the MSE baseline without symmetry was $0.179$. This comparison changes both the penalty and augmentation, so their individual contributions remain unresolved.

\subsection{Experiment 4: Dense Multi-Object \texorpdfstring{$360^\circ$}{360-deg} Metric Depth Field (Generalizing \texorpdfstring{$360^\circ$}{360-deg}-JEPA)}
\label{sec:exp4}

To move beyond single-landmark $d{=}3$ representations, we evaluate Proposition~\ref{prop:dense_se3} on a dense multi-object $32{\times}64$ equirectangular $360^\circ$ benchmark (100 train / 25 val / 35 untouched test episodes $\times$ 20 steps) containing a textured static floor ($44.3\%$ of rays), \textbf{4 distinct textured static 3D spheres} at varying depths ($4.8\%$), a far-field skybox ($\kappa^* = 0$, $49.6\%$), z-buffer mutual occlusion, and an independently moving foreground distractor ($1.3\%$). All five methods share an identical 58,241-parameter circular-padding spherical U-Net (\texttt{DenseSphereUNet}, pure RGB input with circular padding, 420 steps, 3 seeds): (1)~a supervised dense oracle trained on ground-truth $\kappa^*$; (2)~our matched rotation-only ($\kappa \equiv 0$) ablation of the pure-$\SO$ ray-alignment objective of~\cite{zhang2026panojepa} (\texttt{so3\_360jepa}, identical architecture, standardized local tokenizer, and Cauchy loss; note that throughout Experiments~4, 6, and~7, \texttt{so3\_360jepa} denotes this controlled $\kappa \equiv 0$ re-implementation rather than the released DINOv3 checkpoints of~\cite{zhang2026panojepa}); (3)~a \texttt{pure\_rotation} ($\Delta t = 0$) control; (4)~classical multi-scale RGB \texttt{dense\_photometric\_sfm}~\cite{zhou2017sfmlearner,godard2019monodepth2}; and (5)~our pure latent-space \texttt{dense\_se3\_360jepa} combining multi-scale ($32{\times}64$ and $16{\times}32$) bidirectional $\SE$ ray warping of standardized $1{\times}1$ local tokenizer embeddings with a scale-normalized Cauchy M-estimator and zero RGB pixel reconstruction loss.

\begin{table}[t]
\centering
\caption{\textbf{Experiment~4 (Dense Multi-Object $360^\circ$ Metric Depth Field, untouched test split, 3 seeds, 58,241-param circular U-Net, 420 steps).} Scenes contain a textured static floor, 4 distinct static 3D spheres, a far-field skybox ($\kappa^*=0$), z-buffer occlusion, and an independently moving distractor. Evaluated strictly on static pixels (all non-distractor rays). Our pure latent-space \texttt{dense\_se3\_360jepa} (zero RGB pixel loss, zero depth labels) jumps $+0.993$ in frozen probe $R^2$ over \texttt{so3\_360jepa}, matches \texttt{dense\_photometric\_sfm} on static disparity $R^2$ and MAE while achieving cleaner zero-disparity sky ($0.048$ vs.\ $0.066$), and collapses to $R^2 = -0.016$ under the $\Delta t = 0$ control.}
\label{tab:exp4_dense}
\footnotesize
\setlength{\tabcolsep}{4.2pt}
\resizebox{\textwidth}{!}{%
\begin{tabular}{@{}lcccccc@{}}
\toprule
Method (3 seeds, matched U-Net) & Direct $\kappa$ $R^2$ & Direct MAE & Direct $r$ & Fg $R^2$ (Floor+Objs) & Sky $\bar{\hat{\kappa}}$ (GT $=0$) & Probe $R^2$ \\
\midrule
\textit{Supervised Dense Oracle (GT $\kappa^*$ labels)} & $+0.957 \pm 0.002$ & $0.0229 \pm 0.0003$ & $+0.979 \pm 0.001$ & $+0.900 \pm 0.005$ & $0.007 \pm 0.001$ & $+0.912 \pm 0.012$ \\
\midrule
\texttt{so3\_360jepa} ($\kappa \equiv 0$ warp control) & --- & --- & --- & --- & --- & $-0.222 \pm 0.703$ \\
\texttt{pure\_rotation} ($\Delta t = 0$, dense $\SE$ control) & $-0.016 \pm 0.007$ & $0.1913 \pm 0.0011$ & $+0.036 \pm 0.040$ & $-1.022 \pm 0.065$ & $0.154 \pm 0.007$ & $+0.441 \pm 0.128$ \\
\texttt{dense\_photometric\_sfm} (RGB pixel warp) & $+0.831 \pm 0.008$ & $0.0606 \pm 0.0009$ & $+0.926 \pm 0.004$ & $+0.820 \pm 0.022$ & $0.066 \pm 0.001$ & $+0.881 \pm 0.006$ \\
\midrule
\textbf{\texttt{dense\_se3\_360jepa} (ours, zero RGB loss)} & \textbf{$+0.820 \pm 0.021$} & \textbf{$0.0602 \pm 0.0041$} & \textbf{$+0.914 \pm 0.009$} & \textbf{$+0.686 \pm 0.043$} & \textbf{$0.048 \pm 0.004$} & \textbf{$+0.771 \pm 0.069$} \\
\bottomrule
\end{tabular}}
\end{table}

\begin{figure}[t]
\centering
\includegraphics[width=\textwidth]{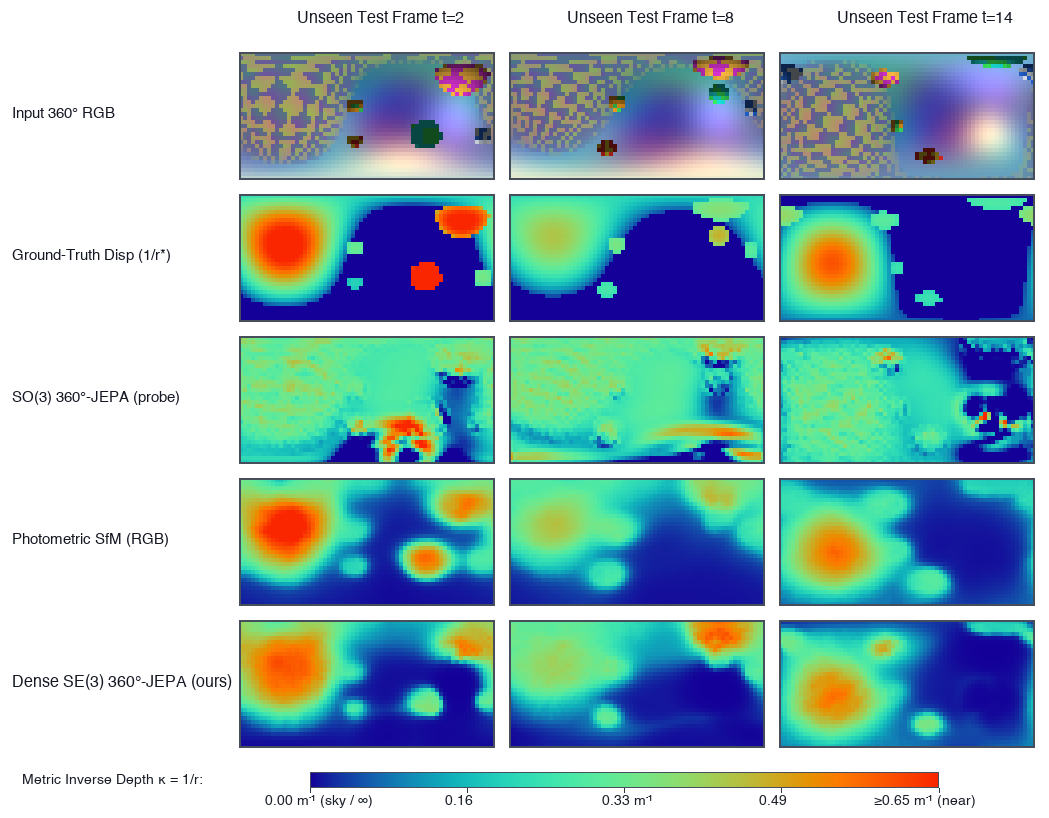}
\caption{Inverse depth on synthetic test frames (Experiment~4, seed~0). The rotation-only probe, RGB warp and latent warp illustrate differences in floor structure and sky predictions. Aggregate scores and the small-object breakdown appear in the accompanying table.}
\label{fig:dense_depth}
\end{figure}

Table~\ref{tab:exp4_dense} summarizes the three seeds. Figure~\ref{fig:dense_depth} shows one example.
\begin{enumerate}[leftmargin=1.4em,itemsep=2pt]
  \item \textbf{Pure latent-space recovery matches RGB Photometric SfM:} With zero RGB pixel loss and zero depth labels, \texttt{dense\_se3\_360jepa} recovers direct metric disparity at $R^2 = +0.820 \pm 0.021$, MAE $0.0602 \pm 0.0041\,\mathrm{m}^{-1}$, and Pearson $r = +0.914 \pm 0.009$, matching \texttt{dense\_photometric\_sfm} ($R^2 = +0.831 \pm 0.008$, MAE $0.0606$, $r = +0.926$) while achieving a cleaner zero-disparity sky ($0.048$ vs.\ $0.066$).
  \item \textbf{$+0.993$ frozen-probe gain over the rotation-only control and sharp $\Delta t = 0$ control:} Under the exact same architecture and tokenizer, setting $\kappa \equiv 0$ (\texttt{so3\_360jepa}) collapses frozen-feature depth probing to $R^2 = -0.222 \pm 0.703$ (vs.\ $+0.771 \pm 0.069$ for \texttt{dense\_se3\_360jepa}), while training \texttt{dense\_se3\_360jepa} on pure rotation ($\Delta t = 0$) collapses direct metric disparity to $R^2 = -0.016 \pm 0.007$ ($r = +0.036$).
  \item \textbf{Small objects.} On the four sphere masks alone, the latent model obtains $R^2=-0.047$ compared with $0.526$ for RGB and $0.502$ for the supervised model. The high aggregate score therefore masks poor within-object depth prediction.
\end{enumerate}

\subsection{Experiment 5: Noisy Integrated Odometry Drift and Uncalibrated Translation Scale}
\label{sec:exp5}

A key practical question for embodied world models is whether $\SE$-equivariant parallax requires noiseless, metrically calibrated ego-motion. We stress-test our single-pass \texttt{se3\_cauchy\_world\_sym} encoder (58,299 params, 150 epochs, $K_{\mathrm{sub}}{=}16$, 3 seeds) on Experiment~3's occluded dynamic-distractor panoramas under seven corrupted training odometry regimes (all evaluated strictly on the untouched private test split, with a self-supervised Cauchy scale schedule normalized solely by the observed trajectory step RMS):
\begin{itemize}[leftmargin=1.4em,itemsep=1pt]
  \item \textbf{Part~A (Integrated 32-step sensor drift):} Independent per-step Gaussian noise is added to both rotation increments ($\sigma_\theta \in \{0^\circ, 1^\circ, 2^\circ, 5^\circ\}$/step) and translations ($\sigma_t \in \{0\%, 5\%, 10\%, 20\%\}$ of step RMS) \emph{before} integrating $\tilde{R}_{t+1} = \exp([\Delta\tilde{\omega}_t]_\times)\tilde{R}_t$ and $\tilde{x}_{t+1} = \tilde{x}_t + \tilde{R}_t^\top \Delta\tilde{t}_t$, producing realistic accumulated end-of-episode drift up to $26.0^\circ$ and $0.86$\,m.
  \item \textbf{Part~B (Uncalibrated translation scale):} (i)~\texttt{uncal\_global\_0.4x} rescales all training translations by an unknown global factor $\alpha = 0.40$ (directly testing Theorem~\ref{thm:se3_ident} Part~2); (ii)~\texttt{uncal\_unit\_dir} discards speed magnitude entirely ($\Delta\tilde{t}_t = \Delta t_t / \|\Delta t_t\|_2$, heading direction only); and (iii)~\texttt{uncal\_ep\_scale} multiplies each training episode by an independent random unknown scale $\alpha_e \sim \mathrm{Uniform}[0.5, 1.5]$ (the monocular visual-odometry regime).
\end{itemize}

\begin{table}[t]
\centering
\caption{Experiment~5. Integrated pose noise and translation scale on the occluded test set. Entries show median (minimum) over three seeds, with 150 epochs and 16 sampled frames per episode. $^\dagger$One seed under low noise and one under unit-length translations performed substantially worse than the median.}
\label{tab:exp5_odometry}
\footnotesize
\setlength{\tabcolsep}{3.6pt}
\resizebox{\textwidth}{!}{%
\begin{tabular}{@{}lcccccc@{}}
\toprule
Training Odometry Condition & End Drift (rot / pos) & $R^2(p_t)$ lin & $R^2(r_t)$ MLP & 5-step $\SE$ $r_{t+5}$ & Learned $\hat{\alpha}$ & Direct Scale-Aligned $R^2$ \\
\midrule
\multicolumn{7}{l}{\textit{Part A: Integrated Per-Step IMU / Visual Odometry Drift (32-step horizon)}} \\
\texttt{clean} ($0^\circ$/step, $0\%$ trans) & $0.0^\circ$ / $0.00$\,m & \textbf{$+0.990$ ($+0.989$)} & \textbf{$+0.914$ ($+0.883$)} & \textbf{$+0.910$ ($+0.884$)} & \textbf{$0.973$ ($0.959$)} & \textbf{$+0.990$ ($+0.989$)} \\
\texttt{low\_noise} ($1^\circ$/step, $5\%$ trans)$^\dagger$ & $5.2^\circ$ / $0.18$\,m & $+0.993$ ($+0.265$) & $+0.897$ ($+0.429$) & $+0.877$ ($-17.722$) & $0.962$ ($0.096$) & $+0.994$ ($-1.764$) \\
\texttt{med\_noise} ($2^\circ$/step, $10\%$ trans) & $10.4^\circ$ / $0.37$\,m & $+0.993$ ($+0.977$) & $+0.902$ ($+0.829$) & $+0.889$ ($+0.821$) & $0.931$ ($0.870$) & $+0.993$ ($+0.977$) \\
\texttt{high\_noise} ($5^\circ$/step, $20\%$ trans) & $26.0^\circ$ / $0.86$\,m & $+0.984$ ($+0.983$) & $+0.912$ ($+0.875$) & $+0.857$ ($+0.799$) & $0.778$ ($0.773$) & $+0.983$ ($+0.983$) \\
\midrule
\multicolumn{7}{l}{\textit{Part B: Uncalibrated Translation Scale (Testing Theorem~\ref{thm:se3_ident} Part~2)}} \\
\texttt{uncal\_global\_0.4x} ($\Delta\tilde{t} = 0.40\,\Delta t$) & $0.0^\circ$ / scale & \textbf{$+0.994$ ($+0.994$)} & \textbf{$+0.906$ ($+0.900$)} & \textbf{N/A$^\ddagger$} & \textbf{$0.390$ ($0.390$)} & \textbf{$+0.994$ ($+0.994$)} \\
\texttt{uncal\_unit\_dir} ($\Delta t/\|\Delta t\|$, heading only)$^\dagger$ & $0.0^\circ$ / scale & $+0.980$ ($+0.294$) & $+0.824$ ($+0.483$) & $+0.617$ ($-2.627$) & $2.197$ ($0.238$) & $+0.981$ ($-1.493$) \\
\texttt{uncal\_ep\_scale} ($\alpha_e \sim U[0.5,1.5]$ / episode) & $0.0^\circ$ / scale & $+0.991$ ($+0.988$) & $+0.888$ ($+0.885$) & $+0.879$ ($+0.874$) & $0.921$ ($0.789$) & $+0.991$ ($+0.988$) \\
\bottomrule
\multicolumn{7}{@{}l@{}}{\scriptsize $^\ddagger$In \texttt{uncal\_global\_0.4x}, test-time zero-shot rollout assumes metric $1.0{\times}$ $\Delta t$ against $0.40{\times}$-scaled latents; scale-aligned direct $R^2$ is $+0.994$ ($+0.994$ min).}
\end{tabular}}
\end{table}

\begin{figure}[t]
\centering
\begin{tikzpicture}
\begin{axis}[
  width=0.88\textwidth,
  height=5.2cm,
  xlabel={Per-step integrated odometry noise (32-step end drift in parentheses)},
  ylabel={Held-Out Test Metric (3-seed median + seeds)},
  xtick={0,1,2,3},
  xticklabels={Clean ($0^\circ$/$0$\,m), Low ($5.2^\circ$/$0.18$\,m), Med ($10.4^\circ$/$0.37$\,m), High ($26.0^\circ$/$0.86$\,m)},
  xmin=-0.28, xmax=3.28,
  ymin=-0.12, ymax=1.16,
  grid=both,
  grid style={gray!20},
  legend style={at={(0.98,0.44)}, anchor=east, font=\footnotesize, fill=white, fill opacity=0.92, cells={anchor=west}},
  tick label style={font=\footnotesize},
  label style={font=\small},
  every axis plot/.append style={line width=1.4pt}
]
  \addplot[color=blue!75!black, mark=*, mark size=2.4pt] coordinates {(0,0.9902) (1,0.9933) (2,0.9927) (3,0.9835)};
  \addlegendentry{3D Position $R^2(p_t)$ (median)}
  \addplot[color=teal!80!black, mark=square*, mark size=2.3pt] coordinates {(0,0.9140) (1,0.8966) (2,0.9018) (3,0.9118)};
  \addlegendentry{Metric Depth $R^2(r_t)$ (median)}
  \addplot[color=violet!80!black, mark=diamond*, dashed, mark size=2.5pt] coordinates {(0,0.9727) (1,0.9624) (2,0.9306) (3,0.7782)};
  \addlegendentry{Learned Scale $\hat{\alpha}$ (ideal $= 1.0$)}
  \addplot[color=orange!85!black, mark=triangle*, dotted, mark size=2.5pt] coordinates {(0,-0.0372) (1,-0.0372) (2,-0.0372) (3,-0.0368)};
  \addlegendentry{Moving Distractor Leakage $R^2(q_{\mathrm{dyn}})$}
  \addplot[only marks, color=blue!55!black, mark=o, mark size=1.8pt, forget plot] coordinates {(-0.04,0.9888) (0.00,0.9922) (0.04,0.9902) (0.96,0.2653) (1.00,0.9933) (1.04,0.9940) (1.96,0.9773) (2.00,0.9930) (2.04,0.9927) (2.96,0.9863) (3.00,0.9835) (3.04,0.9827)};
  \addplot[only marks, color=teal!65!black, mark=square, mark size=1.7pt, forget plot] coordinates {(-0.04,0.8828) (0.00,0.9140) (0.04,0.9421) (0.96,0.4288) (1.00,0.8972) (1.04,0.8966) (1.96,0.8285) (2.00,0.9102) (2.04,0.9018) (2.96,0.9138) (3.00,0.8750) (3.04,0.9118)};
\end{axis}
\end{tikzpicture}
\caption{Odometry sensitivity in Experiment~5. Lines show medians and hollow markers show individual runs. The low-noise condition has the largest between-seed spread in position and range.}
\label{fig:exp5_odometry}
\end{figure}
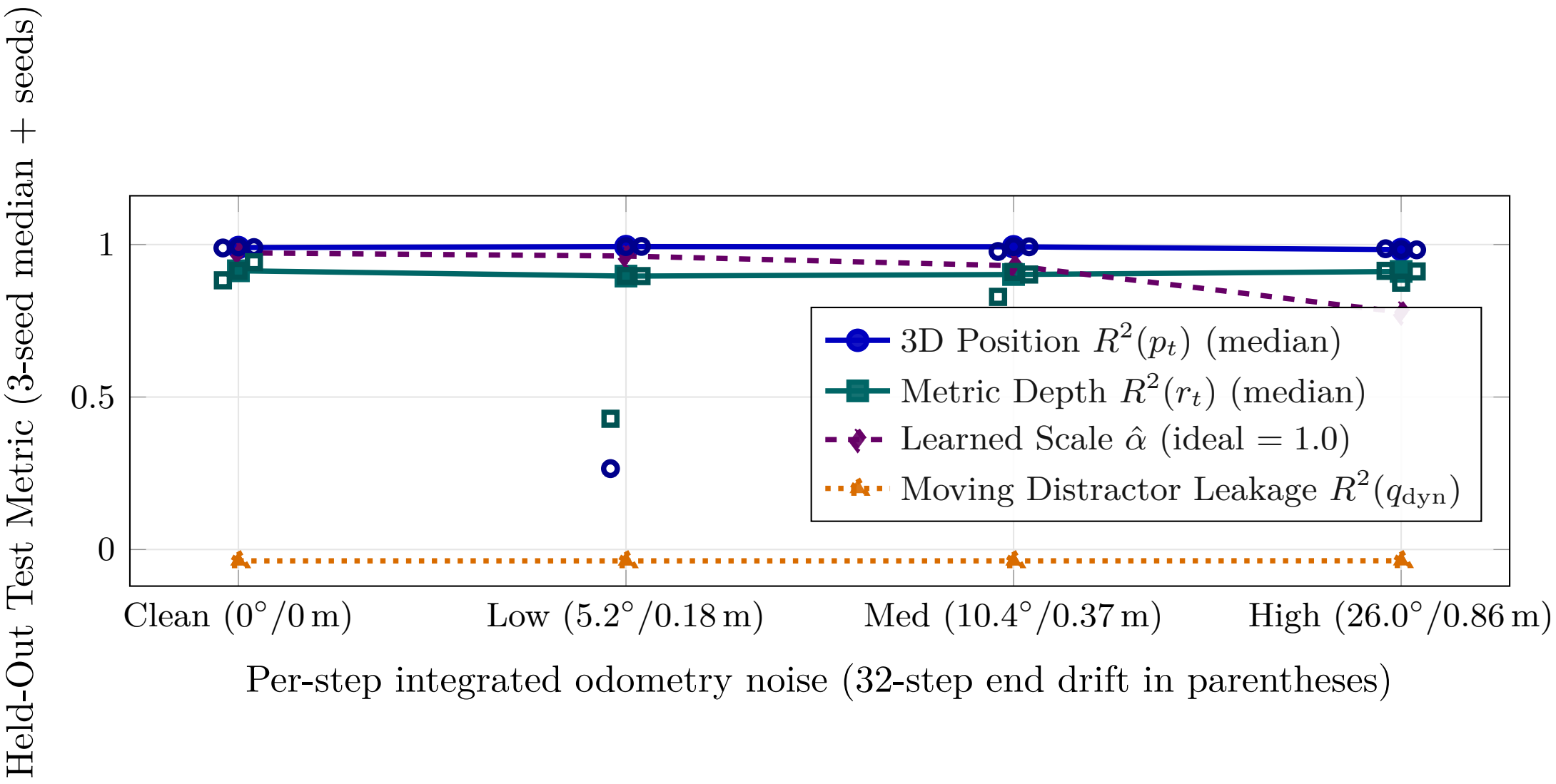

Table~\ref{tab:exp5_odometry} and Figure~\ref{fig:exp5_odometry} reveal three striking robustness properties:
\begin{enumerate}[leftmargin=1.4em,itemsep=2pt]
  \item \textbf{Integrated drift.} Median position and range $R^2$ are $0.993$ and $0.902$ at medium noise and $0.984$ and $0.912$ at high noise. At low noise one run has position $R^2=0.265$ and five-step range $R^2=-17.722$. These outcomes show substantial seed sensitivity even when median scores stay high.
  \item \textbf{Common scale.} Multiplying translations by $0.40$ gives median estimated scale $0.390$ and median scale-aligned direct $R^2=0.994$. This evaluates shape after calibration.
  \item \textbf{Variable scale.} With independent episode scales drawn uniformly from $[0.5,1.5]$, median position and range $R^2$ are $0.991$ and $0.888$. With unit-length translation steps they fall to $0.980$ and $0.824$, with worst-seed values of $0.294$ and $0.483$.
\end{enumerate}

\subsection{Experiment 6: Real-World Holo360D Multi-Scene Indoor+Outdoor Panoramas and Exposure Augmentation}
\label{sec:exp6}

We evaluate the warp in Proposition~\ref{prop:dense_se3} on real-world handheld $360^\circ$ camera+LiDAR video from Holo360D~\cite{ou2026holo360d}, which introduces real JPEG compression, textureless white ceilings and walls, outdoor sky, moving pedestrians/vehicles, rolling camera tilt, and masked human operators. We stream 9 official scenes at $64{\times}128$ resolution---6 official \texttt{train} scenes (4 indoor: \texttt{Indoor\_012/013/014/017}; 2 outdoor: \texttt{Outdoor\_008/010}; 100 frames/scene, training strictly on frames $0\text{--}79$ with exact circular azimuthal-roll augmentation) and 3 held-out official \texttt{test} buildings (\texttt{Indoor\_001}, \texttt{Indoor\_016}, \texttt{Outdoor\_004}; 45 frames/scene)---verifying exact canonical $\SE$ pose-to-ERP alignment on all 9 scenes (0.8--8.1\,cm median LiDAR reprojection error, cutting RGB warp L1 error by $25\text{--}58\%$ relative to $\SO$). All ten methods (30 independently trained models across 3 seeds) share a matched 119,733-parameter 4-scale circular-padding U-Net trained from scratch for 420 steps, weighting warping and \VICReg losses strictly over valid non-operator pixels (and sharing the same standard $0.002$ edge-aware disparity smoothness~\cite{godard2019monodepth2}). For real compressed panoramas, we pair our stop-gradient detached tokenizer $E_\phi$ with \emph{per-frame masked input standardization} $\tilde{I}_t = (I_t - \mu_t)/\sigma_t$ (in the absence of clipping and numerical stabilization, yielding invariance to per-frame affine exposure shifts $I'_t = \gamma_t I_t + \beta_t$). We evaluate against real LiDAR \texttt{mesh\_depth} on both held-out future viewpoints ($t \ge 80$) and the 3 unseen test buildings, under clean video (Part~A) and training with per-frame exposure jitter ($\gamma_t \in [0.6, 1.5]$, $\beta_t \in [-0.12, 0.12]$; Part~B), where we add two controlled exposure-robust photometric baselines---per-frame standardized RGB (\texttt{dense\_photometric\_std}, isolating standardization from latent tokenization) and circular Monodepth2 SSIM+L1 (\texttt{dense\_photometric\_ssim}~\cite{godard2019monodepth2})---plus a stop-gradient detached $3{\times}3$ local-patch tokenizer ($d{=}8$).
In both real-video experiments the zero-translation control keeps the recorded frames and sets the supplied translation to zero. The footage still contains parallax. Exposure jitter changes training inputs only. We evaluate all models on unmodified images.
\begin{table}[t]
\centering
\caption{\textbf{Experiment~6 (Real-World Holo360D~\cite{ou2026holo360d} Multi-Scene Indoor+Outdoor $360^\circ$ Benchmark, $64{\times}128$, 3 seeds, 119,733-param circular U-Net, 420 steps).} Trained strictly from scratch on 6 real scenes (4 Indoor + 2 Outdoor, frames $0\text{--}79$, no depth targets in self-supervised losses) and evaluated against real LiDAR \texttt{mesh\_depth} on (i)~held-out future viewpoints ($t \ge 80$) and (ii)~3 held-out official Holo360D test buildings (\texttt{Indoor\_001}, \texttt{Indoor\_016}, \texttt{Outdoor\_004}). \emph{Top:} Clean real video. \emph{Bottom:} Per-frame camera auto-exposure jitter ($\gamma_t \in [0.6, 1.5]$, $\beta_t \in [-0.12, 0.12]$), including controlled per-frame standardized RGB (\texttt{dense\_photometric\_std}) and Monodepth2 SSIM+L1 (\texttt{dense\_photometric\_ssim}) baselines alongside our detached $1{\times}1$ and $3{\times}3$ latent tokenizers. $^\dagger$SSIM+L1 suffers catastrophic collapse on 1/3 seeds (seed~0 held-out $R^2 = -0.710$, $r = -0.162$, unseen $R^2 = -0.415$).}
\label{tab:exp6_holo360d}
\footnotesize
\setlength{\tabcolsep}{3.5pt}
\resizebox{\textwidth}{!}{%
\begin{tabular}{@{}lcccccc@{}}
\toprule
Method (3 seeds, matched U-Net) & Held-out Dir $R^2$ & Held-out $r$ & Held-out $\delta_1$ & Held-out Probe $R^2$ & Unseen Dir $R^2$ & Unseen $r$ \\
\midrule
\multicolumn{7}{l}{\textit{Part A: Standard Real-World Holo360D (6 Train Scenes $\to$ Held-Out Viewpoints \& 3 Unseen Test Buildings)}} \\
\textit{Supervised LiDAR Oracle (real GT $d^*$ labels)} & $+0.640 \pm 0.022$ & $+0.826 \pm 0.009$ & $41.7\% \pm 1.3\%$ & $+0.658 \pm 0.029$ & $-0.020 \pm 0.225$ & $+0.405 \pm 0.164$ \\
\midrule
\texttt{so3\_360jepa} ($\kappa \equiv 0$ warp control) & --- & --- & --- & $+0.109 \pm 0.056$ & --- & --- \\
\texttt{pure\_rotation} ($\Delta t = 0$, real $\SE$ control) & $-0.671 \pm 0.037$ & $-0.058 \pm 0.071$ & $10.5\% \pm 1.1\%$ & $+0.139 \pm 0.068$ & $-0.434 \pm 0.035$ & $-0.041 \pm 0.011$ \\
\texttt{dense\_photometric\_sfm} (RGB pixel warp) & $+0.581 \pm 0.006$ & $+0.777 \pm 0.009$ & $39.2\% \pm 1.9\%$ & $+0.561 \pm 0.024$ & $-0.045 \pm 0.049$ & $+0.314 \pm 0.066$ \\
\textbf{\texttt{dense\_se3\_360jepa} (ours, $1{\times}1$ latent)} & \textbf{$+0.102 \pm 0.051$} & \textbf{$+0.625 \pm 0.011$} & \textbf{$34.8\% \pm 1.8\%$} & \textbf{$+0.402 \pm 0.050$} & \textbf{$-0.197 \pm 0.122$} & \textbf{$+0.121 \pm 0.108$} \\
\midrule
\multicolumn{7}{l}{\textit{Part B: Real-World Per-Frame Auto-Exposure Jitter ($\gamma_t \in [0.6, 1.5]$, $\beta_t \in [-0.12, 0.12]$)}} \\
\texttt{dense\_photometric\_sfm} (raw RGB) & $-0.284 \pm 0.184$ & $+0.264 \pm 0.199$ & $27.4\% \pm 1.4\%$ & $+0.234 \pm 0.054$ & $-0.312 \pm 0.053$ & $-0.048 \pm 0.078$ \\
\texttt{dense\_photometric\_std} (per-frame std RGB) & $+0.003 \pm 0.070$ & $+0.508 \pm 0.049$ & $33.7\% \pm 0.4\%$ & $+0.456 \pm 0.077$ & $-0.135 \pm 0.054$ & $+0.142 \pm 0.085$ \\
\texttt{dense\_photometric\_ssim} (SSIM+L1~\cite{godard2019monodepth2})$^\dagger$ & $+0.088 \pm 0.575$ & $+0.446 \pm 0.432$ & $34.9\% \pm 5.0\%$ & $+0.427 \pm 0.122$ & $-0.085 \pm 0.235$ & $+0.242 \pm 0.167$ \\
\texttt{dense\_se3\_360jepa} (ours, $1{\times}1$ pointwise) & $-0.009 \pm 0.079$ & $+0.542 \pm 0.019$ & $30.5\% \pm 4.2\%$ & $+0.354 \pm 0.012$ & $-0.105 \pm 0.054$ & $+0.218 \pm 0.006$ \\
\textbf{\texttt{dense\_se3\_360jepa} (ours, $3{\times}3$ detached)} & \textbf{$+0.051 \pm 0.035$} & \textbf{$+0.580 \pm 0.010$} & \textbf{$33.1\% \pm 1.1\%$} & \textbf{$+0.491 \pm 0.102$} & \textbf{$-0.025 \pm 0.064$} & \textbf{$+0.302 \pm 0.127$} \\
\bottomrule
\end{tabular}}
\end{table}

\begin{figure}[t]
\centering
\includegraphics[width=\textwidth]{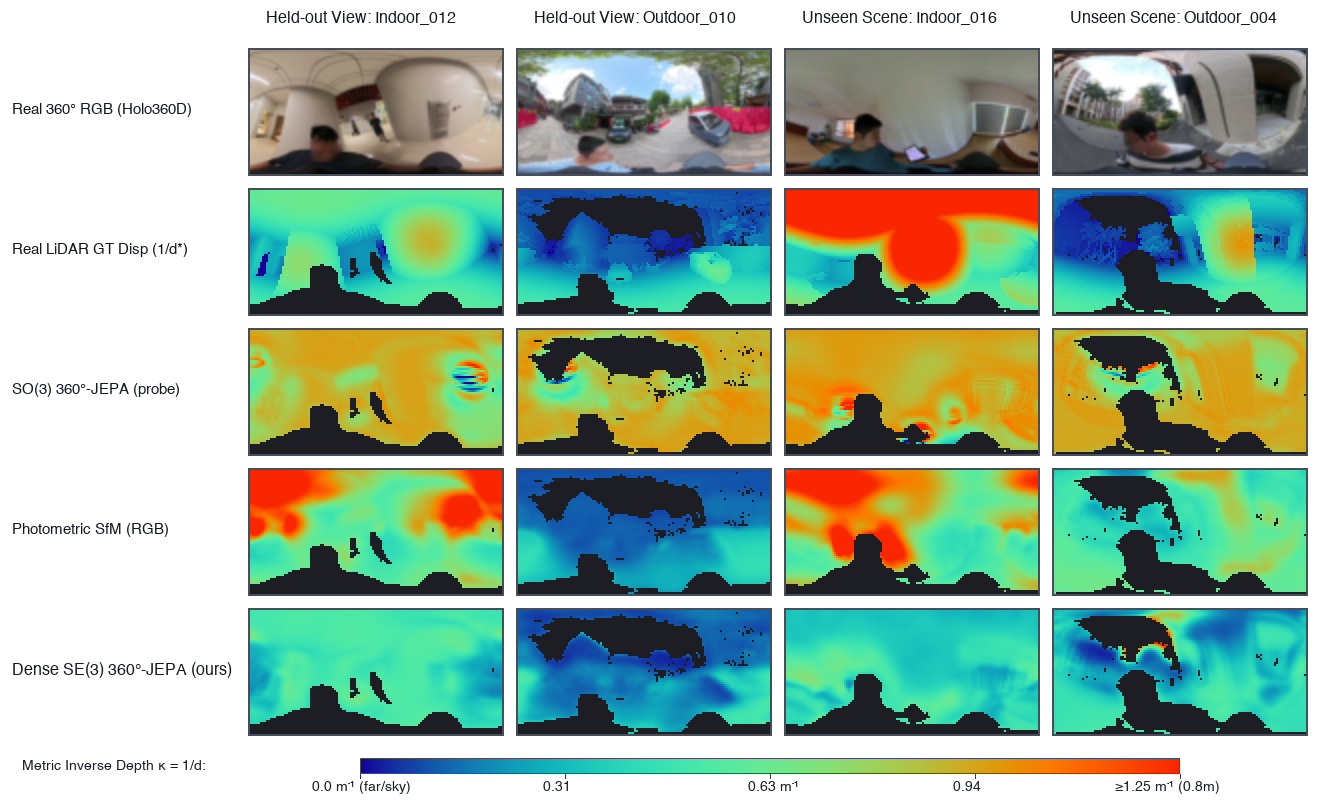}
\caption{\textbf{Real-world Holo360D~\cite{ou2026holo360d} indoor and outdoor $360^\circ$ metric inverse-depth recovery (Experiment~6, $64{\times}128$, seed~0).} Dark regions mark the dataset's valid-pixel/operator masks. Pure $\SO$ \texttt{so3\_360jepa} (row~3, linear probe) collapses toward flat high disparity across both rooms and distant outdoor sky/trees. Trained purely from scratch with zero RGB loss and zero depth labels, \texttt{dense\_se3\_360jepa} (row~5) separates far outdoor sky and buildings (deep blue in \texttt{Outdoor\_010} and unseen \texttt{Outdoor\_004}) from near streets, archways, and atrium walls.}
\label{fig:holo360d_depth}
\end{figure}

Table~\ref{tab:exp6_holo360d} and Figure~\ref{fig:holo360d_depth} establish four real-world findings:
\begin{enumerate}[leftmargin=1.4em,itemsep=2pt]
  \item \textbf{Rotation-only controls:} On real indoor/outdoor panoramas, pure $\SO$ \texttt{so3\_360jepa} achieves only $+0.109 \pm 0.056$ held-out probe $R^2$ (vs.\ $+0.402 \pm 0.050$ for \texttt{dense\_se3\_360jepa}, a $+0.293$ gain), while the $\Delta t = 0$ warp control collapses to direct $R^2 = -0.671$ ($r = -0.058$, $\delta_1 = 10.5\%$).
  \item \textbf{Pure-latent metric recovery on real video (Part~A):} With zero RGB pixel decoder and zero depth labels, our $1{\times}1$ pointwise \texttt{dense\_se3\_360jepa} reaches held-out $r = +0.625 \pm 0.011$ and $\delta_1 = 34.8\% \pm 1.8\%$ (within $4.4$\,pts of clean RGB Photometric SfM's $39.2\%$ and $6.9$\,pts of the supervised LiDAR oracle's $41.7\%$). On clean constant-exposure video, raw RGB warping retains higher held-out direct $R^2$ ($+0.581$ vs.\ $+0.102$).
  \item \textbf{Training with exposure jitter.} Standardizing RGB increases held-out $R^2$ from $-0.284$ to $0.003$. The detached $3\times3$ tokenizer reaches $0.051\pm0.035$ on the same split, but its unseen-scene $R^2$ remains negative ($-0.025$).
  \item \textbf{Cross-building results from 6 scratch scenes:} Training a 119k-parameter CNN from scratch on only 6 scenes limits zero-shot generalization to unseen building layouts even for the supervised LiDAR oracle ($R^2 = -0.020$, $r = +0.405$), directly motivating the pretrained ViT-S/14 scaling benchmark in Experiment~7 below.
\end{enumerate}

\subsection{Experiment 7: Pretrained DINOv2 ViT-S/14 Scaling and Zero-Shot Cross-Building Generalization on Holo360D}
\label{sec:exp7}

We use pretrained DINOv2 ViT-S/14 features~\cite{oquab2023} from blocks 2, 5, 8 and 11 with a circular-padding DPT-style decoder~\cite{ranftl2021}. The configuration uses 18 training scenes (64 training and 16 reserved frames per scene) and six test scenes (36 frames each) at $140\times280$. Each of ten configurations runs for 700 steps on a Tesla T4 with batch size 10 and three seeds. The backbone is frozen for 120 steps. AdamW learning rates are $5\times10^{-5}$ for the backbone and $10^{-3}$ for the decoder. Latent training uses symmetric masked Cauchy warp losses at strides 1, 2 and 4 with weights 1, 0.5 and 0.25, detached target tokens, spatial variance and covariance regularization, an auxiliary deep feature loss and edge-aware smoothness.
    
\paragraph{Scene selection and evaluation.}
The data preparation code interleaves indoor and outdoor candidates and screens both splits using reference depth. It skips a scene if the sampled RGB warp error with reference depth exceeds or equals the rotation-only error plus $0.005$. This check can favor scenes consistent with rigid parallax. The saved run summary lacks the complete candidate and rejection log. Results therefore describe a selected subset of the official splits. The self-supervised losses do not use depth targets, but screening, supervised baselines and probe fitting use depth information.

For each seed we pool valid masked pixels with reference depth between $0.30$ and $50$ m. We clip inverse depths to $[0,2]$ in $\mathrm{m}^{-1}$ for $R^2$, Pearson correlation and MAE. For $\delta_1$ we clip depths to $[0.30,25]$ m and count ratios $\max(\hat d/d,d/\hat d)<1.25$ without median alignment. The probe is ridge regression on standardized frozen features using up to 60,000 labeled training pixels. Reported spreads are population standard deviations over seeds, with no estimate of scene sampling uncertainty.

\begin{table}[t]
\centering
\caption{\textbf{Experiment~7. DINOv2 ViT-S/14 on selected Holo360D scenes.} Means and standard deviations across 3 seeds. Direct predictions and supervised linear probes are reported separately. Part B varies training exposure only. $^\star$The rotation-only test probe has $R^2=-0.836\pm0.134$.}
\label{tab:exp7_vit_gpu}
\footnotesize
\setlength{\tabcolsep}{3.5pt}
\resizebox{\textwidth}{!}{%
\begin{tabular}{@{}lcccccc@{}}
\toprule
Method (3 seeds, 23.0M DINOv2 ViT-S/14) & Unseen Dir $R^2$ & Unseen $r$ & Unseen MAE $\downarrow$ & Unseen $\delta_1$ & Held-out Dir $R^2$ & Held-out Probe $R^2$ \\
\midrule
\multicolumn{7}{l}{\textit{Part A: Clean Real-World Holo360D (18 Training Scenes $\to$ 6 Screened Test Scenes)}} \\
\textit{Supervised LiDAR Oracle (real GT $d^*$ labels)} & $+0.547 \pm 0.028$ & $+0.789 \pm 0.016$ & $0.167 \pm 0.006$ & $39.0\% \pm 0.8\%$ & $+0.911 \pm 0.006$ & $+0.905 \pm 0.004$ \\
\midrule
\texttt{so3\_360jepa} ($\kappa \equiv 0$ warp control)$^\star$ & --- & --- & --- & --- & --- & $+0.296 \pm 0.085$ \\
\texttt{pure\_rotation} ($\Delta t = 0$, ViT control) & $-0.348 \pm 0.043$ & $-0.058 \pm 0.048$ & $0.291 \pm 0.005$ & $13.8\% \pm 1.2\%$ & $-0.535 \pm 0.031$ & $+0.314 \pm 0.061$ \\
\texttt{dense\_photometric\_sfm} (RGB pixel warp) & $+0.0045 \pm 0.2024$ & $+0.540 \pm 0.072$ & $0.236 \pm 0.016$ & $34.1\% \pm 1.3\%$ & $+0.718 \pm 0.041$ & $+0.773 \pm 0.028$ \\
\texttt{dense\_se3\_360jepa} (ours, $1{\times}1$ pointwise) & $+0.337 \pm 0.078$ & $+0.601 \pm 0.045$ & $0.188 \pm 0.005$ & $38.1\% \pm 1.8\%$ & $+0.177 \pm 0.075$ & $+0.684 \pm 0.046$ \\
\textbf{\texttt{dense\_se3\_360jepa} (ours, $3{\times}3$ detached)} & \textbf{$+0.420 \pm 0.088$} & \textbf{$+0.650 \pm 0.066$} & \textbf{$0.179 \pm 0.017$} & \textbf{$38.6\% \pm 2.8\%$} & \textbf{$+0.226 \pm 0.050$} & \textbf{$+0.655 \pm 0.041$} \\
\midrule
\multicolumn{7}{l}{\textit{Part B: Exposure Jitter During Training ($\gamma_t \in [0.6, 1.5]$, $\beta_t \in [-0.12, 0.12]$)}} \\
\texttt{dense\_photometric\_sfm} (raw RGB) & $-0.030 \pm 0.155$ & $+0.280 \pm 0.128$ & $0.236 \pm 0.015$ & $28.7\% \pm 1.4\%$ & $-0.214 \pm 0.167$ & $+0.323 \pm 0.096$ \\
\texttt{dense\_photometric\_std} (per-frame std RGB) & $+0.300 \pm 0.049$ & $+0.566 \pm 0.036$ & $0.199 \pm 0.003$ & $34.2\% \pm 1.5\%$ & $+0.186 \pm 0.093$ & $+0.466 \pm 0.036$ \\
\texttt{dense\_photometric\_ssim} (SSIM+L1~\cite{godard2019monodepth2}) & $+0.343 \pm 0.149$ & $+0.611 \pm 0.110$ & $0.204 \pm 0.022$ & $32.9\% \pm 3.5\%$ & $+0.439 \pm 0.104$ & $+0.731 \pm 0.039$ \\
\textbf{\texttt{dense\_se3\_360jepa} (ours, $3{\times}3$ detached)} & \textbf{$+0.365 \pm 0.044$} & \textbf{$+0.616 \pm 0.031$} & \textbf{$0.181 \pm 0.005$} & \textbf{$39.9\% \pm 1.5\%$} & \textbf{$+0.182 \pm 0.074$} & \textbf{$+0.665 \pm 0.087$} \\
\bottomrule
\end{tabular}}
\end{table}

\begin{figure}[p]
\centering
\includegraphics[width=0.97\textwidth]{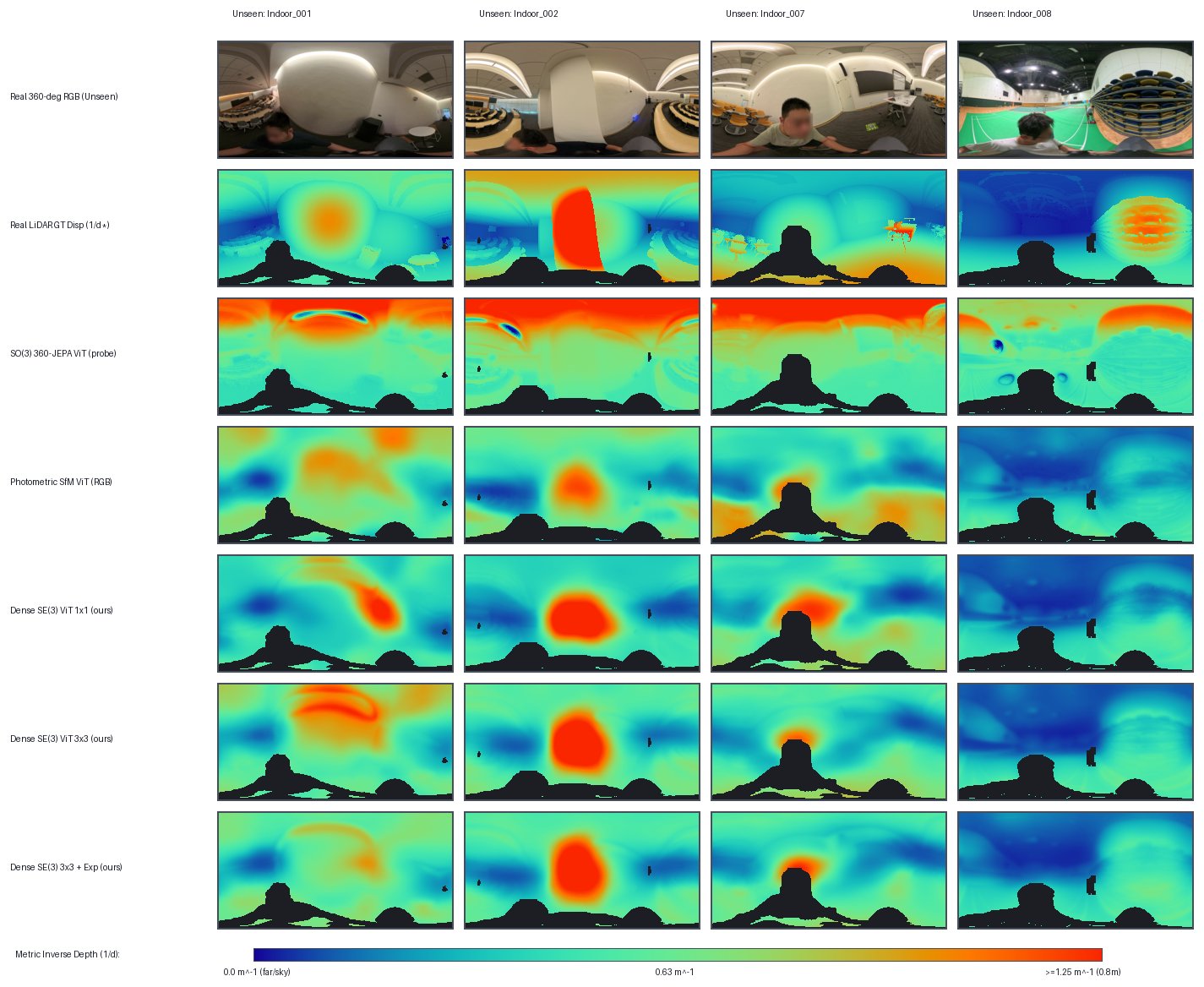}
\caption{Experiment~7, seed~1. Qualitative inverse-depth maps on four test scenes. The last row uses a model trained with exposure jitter. The rotation-only row shows a fitted probe, whereas the dense models predict inverse depth directly.}
\label{fig:vit_unseen}
\end{figure}

Table~\ref{tab:exp7_vit_gpu} and Figure~\ref{fig:vit_unseen} show a reversal between evaluation splits. On held-out training-scene views, raw RGB yields direct $R^2=0.718$ versus $0.226$ for detached $3\times3$ tokens. On test scenes the respective seed scores are $(0.247,-0.249,0.016)$ and $(0.506,0.455,0.299)$. The supervised baseline has higher mean test $R^2$ ($0.547$) than the latent model ($0.420$), despite similar $\delta_1$ values ($39.0\%$ and $38.6\%$).

With exposure jitter during training, the latent model has the highest mean test $R^2$ among the four methods evaluated ($0.365$ versus $0.343$ for SSIM+L1). SSIM+L1 scores higher on seed 0 ($0.544$ versus $0.422$). Three seeds do not establish a reliable advantage for this small mean difference.

\subsection{Experiment 7C. Unscreened comparison on all 16 Holo360D test scenes}
\label{sec:unscreened}

We repeated the clean RGB and detached $3\times3$ latent runs with a fixed scene list. Before fetching the frames, we selected the first 18 single-archive training scenes in a two-indoor, one-outdoor interleaving of the sorted lists. We included every test scene (12 indoor, 4 outdoor), reading both archives for Outdoor~019. We sampled 36 frames per test scene using the original central-window rule, for 576 panoramas. Every model scored the same 17,464,374 valid pixels. The reference-depth warp check was logged but never used for inclusion. One training scene (Indoor~017) and no test scenes would have failed this check.

We trained both methods from the same pretrained backbone for 700 optimization steps per seed with the settings of Experiment~7A. The primary endpoint was pooled inverse-depth $R^2$. The secondary scene average computes $R^2$ separately against each scene's own mean and averages the 16 scores equally. This changes the denominator as well as the weighting. We also report pooled inverse-depth MAE and unscaled depth accuracy.

\begin{table}[htbp]
\centering
\caption{Unscreened Holo360D results. Mean rows average the three fitted models' scores. The six-scene results in Table~\ref{tab:exp7_vit_gpu} use a different training and evaluation protocol.}
\label{tab:unscreened}
\small
\begin{tabular}{llrrrr}
\toprule
Method & Seed & Pooled $R^2$ & Scene mean $R^2$ & MAE ($\mathrm{m}^{-1}$) & $\delta_1$ \\
\midrule
RGB reprojection & 0 & $0.537$ & $0.064$ & $0.233$ & $38.0\%$ \\
RGB reprojection & 1 & $0.595$ & $0.180$ & $0.218$ & $41.3\%$ \\
RGB reprojection & 2 & $0.510$ & $-0.189$ & $0.241$ & $39.1\%$ \\
RGB reprojection & Mean & $0.548$ & $0.018$ & $0.231$ & $39.5\%$ \\
\midrule
Latent warp & 0 & $0.337$ & $0.156$ & $0.253$ & $39.7\%$ \\
Latent warp & 1 & $0.111$ & $-0.051$ & $0.291$ & $36.1\%$ \\
Latent warp & 2 & $0.214$ & $0.022$ & $0.276$ & $37.6\%$ \\
Latent warp & Mean & $0.221$ & $0.043$ & $0.273$ & $37.8\%$ \\
\bottomrule
\end{tabular}
\end{table}

RGB reprojection led on pooled $R^2$ in all three seeds and reduced mean inverse-depth MAE from $0.273$ to $0.231$ m$^{-1}$. The mean paired difference in pooled $R^2$ (latent minus RGB) was $-0.327$. The scene average favored latent warping by $0.025$, but the paired differences varied across seeds ($+0.092,-0.230,+0.212$). We do not infer a consistent advantage on this secondary measure. The training list and test coverage changed together, so the reversal cannot be attributed to a single selection decision. We did not repeat the exposure-jitter comparison in this experiment.

\section{Limitations and Open Questions}
\label{sec:limitations}

The global uniqueness result requires shared offsets and centered sampling. Neither condition is guaranteed in new environments. Dense identification requires matches that repeated textures and occlusion can destroy. Pose scale must be supplied or calibrated for absolute range. Good probe scores after rescaling do not establish recovery in meters. Experiments~6 and~7 vary architecture, initialization, resolution and scene count together, so they cannot isolate the effect of pretraining. Experiment~7C covers every test scene but samples only 36 frames per scene. Further work should vary training selection and test coverage independently and compare against the released $360^\circ$-JEPA model.

\section{Conclusion}
\label{sec:conclusion}

Rotation supplies exact correspondences without specifying range. Translation penalizes sky-only global predictions and identifies per-ray range when the baseline is transverse and the correspondence unique. Our experiments show where the resulting objectives help and where they remain fragile. The advantage of latent warping on the initial six scenes did not replicate on the full set of test scenes. Both losses exploit parallax, and the geometric identifiability argument alone gives no reason to expect one representation to outperform the other.

\vspace{-6pt}
\section*{Acknowledgments}
These theoretical results, multi-seed spherical benchmarks, real-world Holo360D evaluations, and verification workflows were powered by Gemini~4 Neon running within the unpublished NOD protocol, with Marco Marchesi as human author.

\end{document}